\documentclass[10pt,twocolumn,letterpaper]{article}
\usepackage[pagenumbers]{cvpr}
\usepackage[T1]{fontenc}
\usepackage{capt-of}
\newcommand{\ours}{UniCross\xspace}
\definecolor{cvprblue}{rgb}{0.21,0.49,0.74}
\usepackage[breaklinks,colorlinks,allcolors=cvprblue]{hyperref}
\hypersetup{
  pdftitle={UniCross: Unified Understanding and Generation across Satellite and Street Views},
  pdfauthor={Zhexiao Xiong, Helen Lei, Tianyi Gao, Feng Qiao, Nathan Jacobs}
}
\title{UniCross: Unified Understanding and\\ Generation across Satellite and Street Views}
\author{%
  Zhexiao Xiong$^{*}$ \quad
  Helen Lei$^{*}$ \quad
  Tianyi Gao$^{*}$ \quad
  Feng Qiao \quad
  Nathan Jacobs\\[0.3em]
  Washington University in St. Louis\\[0.1em]
  {\small $^{*}$\,Equal contribution}%
}

\begin{document}
\twocolumn[{%
\renewcommand\twocolumn[1][]{#1}%
\maketitle
\begin{center}
  \includegraphics[width=\textwidth]{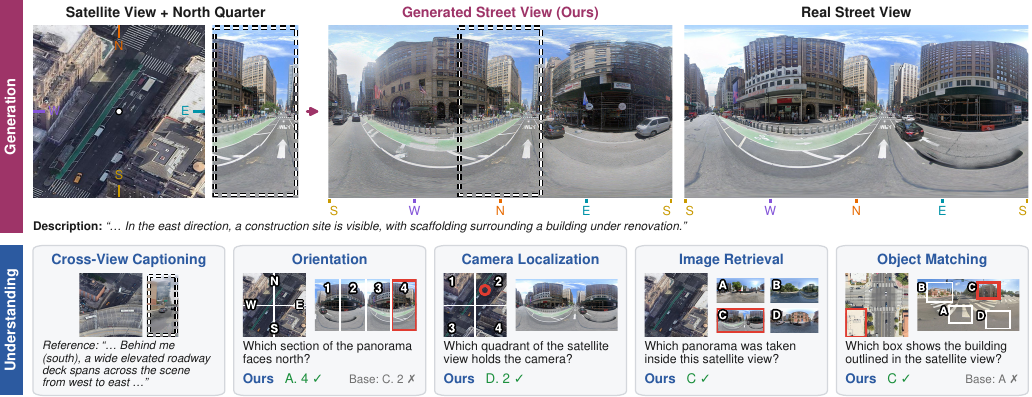}
  \captionof{figure}{%
    One model for both views of a place.
    Top: \ours completes the full $360^\circ$ panorama from a satellite image, the north-facing quarter of the panorama, marked by the dashed boxes, and a text description.
    Bottom: the same model describes the full surroundings from the satellite image and the north-facing quarter alone, and answers questions that relate the two views.
    Red marks the correct answers.}
  \label{fig:teaser}
\end{center}%
\vspace{1em}
}]

\begin{abstract}
A model can relate a satellite image to a street-level panorama of the same place in two ways: it can reason about how the two views correspond, or it can generate one view from the other.
Existing methods address the two abilities separately, and the unified multimodal model we build on answers cross-view orientation questions close to chance level.
We observe that both abilities rest on one correspondence that the known camera position and heading determine in closed form.
Cross-view questions supervise this correspondence at single points, and cross-view generation supervises it in every direction.
We therefore present \ours, a single model trained jointly on a family of cross-view understanding tasks and on cross-view generation.
For understanding, \ours answers cross-view questions on orientation, camera localization, image retrieval, object matching and object attribute recognition.
For generation, it completes the full $360^\circ$ panorama from the satellite image, a quarter of the panorama and a text description.
On UrBench, at locations excluded from our training questions, \ours raises the accuracy on the five corresponding tasks from 38.5\% for its base model to 64.4\%, and on orientation from 25.5\% to 90.6\%.
On CVG-Text, the LPIPS of its generated region is 0.46, below the 0.56 of the best general image generator given the same inputs.
Compared with single-task training on the same number of samples, joint training raises orientation accuracy by 7.6 points and brings the generated panoramas closer to the real ones in DINOv2 similarity. Our code will be publicly available.
\end{abstract}

\vspace{-10pt}
\section{Introduction}
\label{sec:intro}

A satellite image shows the layout of a place from above, and a street-level panorama shows how the same place looks from the ground.
Relating the two views supports cross-view geo-localization~\cite{workman2015wide,zhu2021vigor} and urban understanding~\cite{zhou2025urbench,zhang2026urbanmllm}, and it takes two forms.
The first is reasoning across the views, such as finding which part of a panorama faces north, where on the satellite image the panorama was taken, or which images show the same place.
The second is imagining one view from the other, such as the rest of a street-level panorama when only its north-facing view and the satellite image are known.
\Cref{fig:teaser} shows both abilities in one model, which answers questions that relate the two views and completes panoramas that match the satellite image.

Existing methods treat the two abilities as separate problems.
Satellite-to-street synthesis methods are dedicated generators that render the street view through an explicit geometric proxy, such as a projection based on scene height~\cite{lu2020geometry,shi2022geometry} or a density field~\cite{Qian_2023_Sat2Density}, and apart from a model that learns synthesis together with retrieval~\cite{toker2021coming}, they do not reason about the views.
Common tasks in cross-view understanding include image retrieval, camera localization, orientation and object matching.
Geo-localization methods each address one or two of them~\cite{shi2019spatial,zhu2021vigor,shi2020looking}, and urban multimodal models answer questions of many types about both views~\cite{zhang2026urbanmllm}, but none of them generates one view from the other.
Both lines depend on how the content of one view appears in the other, yet each learns this correspondence on its own and from only one kind of supervision.

The two abilities rest on one correspondence, which makes them natural to learn in one model.
To generate a panorama, a model has to know what lies along each direction of the satellite image, and to find which part of a panorama faces north, it has to locate the same direction in both views.
Questions thus supervise the correspondence at single points and generation supervises it in every direction, and in one model both kinds of supervision shape the same weights.
Unified multimodal models already understand and generate images in one network~\cite{zhou2025transfusion,xie2025show,chen2025januspro,deng2025bagel,cui2025emu35}, but none of them is trained to relate satellite and street views.

We present \ours, a single model trained for cross-view understanding and generation on supervision derived from registered views.
In registered views, the panorama is centered on north and the satellite image is north-up and centered on the camera, so compass directions and camera positions map between the two views in closed form.
We compute the answers to orientation, camera localization and image retrieval questions from this map without manual labels, and use each registered pair directly as a generation sample.
From CVG-Text~\cite{ye2025cvgtext} we build 49{,}820 such questions and 20{,}523 generation samples, and OmniCity~\cite{li2023omnicity} adds 20{,}000 building-level questions from its annotations.
We balance the answers over the option letters and remove the size cue of the answer box in object matching, because a model trained with such a cue learns it, as \cref{sec:exp_abl} shows.
Every training update combines questions or captions with generation samples in equal numbers, and both losses update the expert that encodes the satellite image.
On UrBench, at locations excluded from our training questions, \ours raises the accuracy on the five tasks that our questions cover from 38.5\% to 64.4\%, with orientation rising from 25.5\% to 90.6\%.
On the CVG-Text test set, it lowers the LPIPS of the generated region from 0.72 for the base model to 0.46, below the 0.56 of the best general image generator that receives the same inputs.
Training the two kinds of tasks together helps each of them: with the same number of samples, a model trained without generation is 7.6 points less accurate on orientation, and a model trained on generation alone produces panoramas with a lower DINOv2 similarity to the real ones.

Our contributions can be summarized as:
\begin{itemize}
  \item We present \ours, a single model that answers cross-view questions and generates street-level panoramas from satellite images, trained jointly on both kinds of tasks, each of which helps the other.
  \item A cross-view training set, which we release, derived automatically from registered satellite and street views and their building annotations, with 20{,}523 generation samples and 69{,}820 questions over five tasks, whose answers are balanced over the option letters. We also show that the box layout reveals most UrBench matching answers, and that a model trained with such cues learns them.
  \item Experiments on UrBench at locations excluded from our training questions and on CVG-Text, where \ours improves cross-view accuracy by 25.9 points over its base model and outperforms general image generators with the same inputs.
\end{itemize}

\section{Related Work}
\label{sec:related}

\paragraph{Satellite-to-street synthesis.}
Methods that synthesize street views from satellite images are dedicated generators, and most of them build on explicit geometry.
Early work predicts the semantic layout of the ground-level panorama from an aerial image and synthesizes the panorama from it~\cite{zhai2017layout}, or translates between the views with conditional GANs~\cite{regmi2018cross}.
Later methods pass the satellite image through a geometric proxy before generating, such as a polar transform~\cite{toker2021coming}, a projection based on scene height~\cite{lu2020geometry,shi2022geometry}, a density field~\cite{Qian_2023_Sat2Density} or a 3D point cloud~\cite{li2021sat2vid,li2024sat2scene}, and CrossViewDiff~\cite{li2024crossviewdiff} turns estimated structure and texture into controls for a diffusion model.
Toker \etal~\cite{toker2021coming} also train synthesis jointly with retrieval, so that synthesis shapes the features used for localization.
Xiong \etal~\cite{xiong2025mvps} condition the synthesis on nearby street-level panoramas in addition to the satellite image, the setting closest to our use of the north quarter.
Apart from this coupling with retrieval, these models only generate.
Our generator uses no geometric proxy and reads the satellite image through attention, and the same model answers questions about the correspondence that generation relies on.
It also receives the north quarter of the panorama and a description, so \cref{sec:exp_gen} compares it with image generators that take the same inputs.

\paragraph{Cross-view understanding.}
Cross-view understanding has centered on geo-localization, which matches a street-level image to geo-tagged satellite images.
Benchmarks such as CVUSA~\cite{workman2015wide}, CVACT~\cite{liu2019lending} and VIGOR~\cite{zhu2021vigor} drove retrieval methods built on a polar transform~\cite{shi2019spatial} or on transformers~\cite{zhu2022transgeo}, and some methods also estimate the orientation of the camera~\cite{shi2020looking}.
Recent work brings in language and large multimodal models.
CVG-Text~\cite{ye2025cvgtext}, the source of our panoramas and descriptions, retrieves satellite images from text descriptions of street views, MMLandmarks~\cite{kristoffersen2026mmlandmarks} links aerial images, ground images, text and coordinates of landmarks, and UrbanMLLM~\cite{zhang2026urbanmllm} trains a multimodal model jointly on satellite and street-view images.
UrBench~\cite{zhou2025urbench} poses multiple-choice questions over urban views and finds that current models behave inconsistently across views, especially on cross-view relations.
These works read the two views but do not generate one from the other.
In our training data, the answers to the correspondence questions follow from the geometry of registered pairs, and the model that answers them also generates the panorama.

\paragraph{Unified multimodal models.}
Unified models understand and generate images within one network.
Transfusion~\cite{zhou2025transfusion} trains one transformer with next-token prediction on text and diffusion on images, Show-o~\cite{xie2025show} combines autoregressive and discrete diffusion modeling, Janus-Pro~\cite{chen2025januspro} decouples the visual encoders of understanding and generation, BAGEL~\cite{deng2025bagel} pretrains a mixture-of-transformer-experts model on trillions of interleaved tokens, and Emu3.5~\cite{cui2025emu35} learns to predict the next vision-language state from video-derived data.
Uni-CoT~\cite{qin2025unicot}, on which we build, extends chain-of-thought reasoning to text and images within one model.
A related line uses generation as a step of reasoning.
MVoT~\cite{li2025mvot} generates images of its reasoning traces for spatial reasoning, and Yang \etal~\cite{yang2026imagine} train a unified model on synthetic scenes to generate a top-down or panoramic thinking image before it answers cross-view spatial questions.
In these methods the generated image is an intermediate step toward an answer.
In our model generation is a task of its own: each generated panorama is compared with the real street view, and both tasks are supervised with real satellite and street-view pairs, whose geometry supplies the answers to the correspondence questions.

\begin{figure*}[t]
  \centering
  \includegraphics[width=\textwidth]{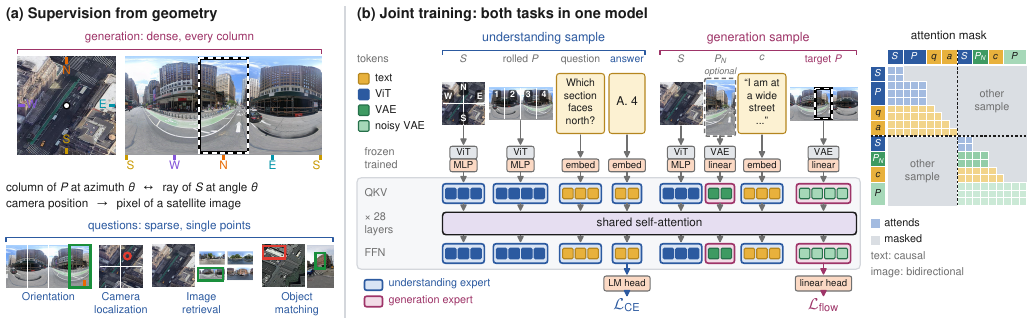}
  \caption{%
    Overview of \ours.
    (a) Registered views give the correspondence between the two views in closed form. Questions supervise it at single points, and generation in every column.
    (b) An understanding sample and a generation sample pass through the same model. In every layer, text and ViT tokens use the understanding expert, VAE tokens use the generation expert, and all tokens share one self-attention.}
  \label{fig:method}
\end{figure*}

\section{Method}
\label{sec:method}

\ours, shown in \cref{fig:method}, is a single model that relates a satellite image $S$ to a street-level panorama $P$ captured at its center.
It answers questions about how the two views correspond, and, given $S$, the north-facing quarter of $P$ and a text description, it generates the full panorama.

Both tasks rest on one correspondence between the two views, which is known in closed form when the views are registered.
In a registered pair, $S$ is north-up and $P$ is an equirectangular image whose center column faces north, with azimuth increasing to the right, so the column of $P$ at azimuth $\theta$ looks along the ray that leaves the center of $S$ at angle $\theta$ clockwise from up.
The pixels of $S$ lie on a regular latitude and longitude grid, so a linear map also takes the position of any nearby camera to a pixel of $S$.
Questions supervise this correspondence sparsely, at single points such as the part of a panorama that faces north, and their answers follow from the registration without manual labels.
Generation supervises it densely, since each column of a generated panorama has to show what lies along its ray in $S$.

\subsection{Model architecture}
\label{sec:prelim}

\ours starts from UniCoT-7B-MoT~\cite{qin2025unicot}, which follows the BAGEL architecture~\cite{deng2025bagel}.
Its language model is a Qwen2.5-7B decoder~\cite{qwen25} in which every layer holds two experts, following the Mixture-of-Transformers design~\cite{liang2024mot}.
The understanding expert processes text tokens and ViT tokens, the patch features of a SigLIP encoder~\cite{zhai2023sigmoid} that reads each image at its native aspect ratio~\cite{dehghani2023navit} and feeds the decoder through an MLP connector.
The generation expert processes VAE tokens of the FLUX autoencoder~\cite{flux2024}, one token per $16\times16$ pixel patch, which a linear layer maps into the decoder.

The two experts are two sets of weights inside the same layer, as \cref{fig:method}b shows.
Let $e(i)$ be the expert of token $i$ and $\mathcal{A}(i)$ the set of tokens that it attends to.
Leaving out normalization and attention heads, a layer updates the hidden state $h_i$ of token $i$ in two steps,
\begin{equation}
  \begin{aligned}
    h_i &\leftarrow h_i + O_{e(i)} \sum_{j\in\mathcal{A}(i)} \alpha_{ij}\, V_{e(j)}\, h_j, \\
    h_i &\leftarrow h_i + \mathrm{FFN}_{e(i)}(h_i),
  \end{aligned}
  \label{eq:layer}
\end{equation}
where $\alpha_{ij}$ is the softmax over $j\in\mathcal{A}(i)$ of the scaled dot product between $Q_{e(i)}h_i$ and $K_{e(j)}h_j$, and $Q$, $K$, $V$, $O$ and $\mathrm{FFN}$ are the projections and the feed-forward network of an expert.
Every token thus uses the weights of its own expert, and the attention sum is the only place where tokens of the two experts meet.
$\mathcal{A}(i)$ holds the earlier tokens for a text token, and the tokens of the same image together with all earlier tokens for an image token.

A language-model head on the understanding expert predicts text.
The answer enters the sequence with teacher forcing, and the head is trained with the cross-entropy $\mathcal{L}_{\mathrm{CE}}$ of each answer token given the tokens before it.
A linear head on the generation expert predicts a velocity for each noisy VAE token and is trained with flow matching~\cite{lipman2023flow,liu2023flow}.
For the VAE tokens $x_0$ of a target image and noise $\epsilon\sim\mathcal{N}(0,I)$, the model receives $x_t=(1-t)\,x_0+t\,\epsilon$ with $t=\mathrm{sigmoid}(u)$ and $u\sim\mathcal{N}(0,1)$~\cite{esser2024scaling}, and minimizes
\begin{equation}
  \mathcal{L}_{\mathrm{flow}} = \frac{1}{|\mathcal{T}|}\sum_{j\in\mathcal{T}} \frac{1}{d}\,\big\lVert \hat v_j-(\epsilon_j-x_{0,j})\big\rVert_2^2,
  \label{eq:flow}
\end{equation}
where $\mathcal{T}$ is the set of target tokens, $\hat v_j$ is the predicted velocity and $d=64$ is the dimension of a VAE token.
VAE tokens of condition images stay clean, with $t=0$, and receive no loss.
Both losses are averaged over the tokens of the global batch, and the model minimizes their sum
\begin{equation}
  \mathcal{L} = \mathcal{L}_{\mathrm{CE}} + \mathcal{L}_{\mathrm{flow}},
  \label{eq:loss}
\end{equation}
where $\mathcal{L}_{\mathrm{CE}}$ is the cross-entropy loss on the answer tokens and $\mathcal{L}_{\mathrm{flow}}$ is the flow-matching loss of \cref{eq:flow}.

\subsection{Cross-view understanding}
\label{sec:und}

Each understanding task gives one or more images with an instruction and expects a text answer.
All tasks except captioning are multiple-choice questions as in UrBench~\cite{zhou2025urbench}.

Four cross-view tasks, shown in \cref{fig:method}a, ask how the two views correspond, and we name them as UrBench~\cite{zhou2025urbench} does.
Orientation~\cite{shi2020looking} finds the heading of a street-level image relative to a north-up satellite image.
Our question shows $S$ and a rolled copy of $P$ split into four sections, and asks which section faces north.
Camera localization~\cite{zhu2021vigor} finds where in a satellite image a street-level image was taken.
Our question shows $P$ and a satellite image whose camera lies away from the center, and asks which quadrant contains the camera.
Image retrieval~\cite{workman2015wide,liu2019lending} finds the image of the same place in the other view.
Our question gives a query in one view and four candidates in the other.
Object matching~\cite{tian2017cross} finds the same object in both views.
Our question applies it to buildings: it marks a building with a box in one view and asks which of four boxes in the other marks it.

Two further tasks ask what a view contains rather than how the views correspond.
Captioning writes the text description of a panorama, which CVG-Text~\cite{ye2025cvgtext} provides for every location and which also conditions generation in \cref{sec:gen}.
Object attribute recognition asks for a property of a marked object.
Our question marks a building in the panorama, or in both views, and asks which of five use categories the building belongs to.

\subsection{Cross-view generation}
\label{sec:gen}

Cross-view generation completes a street-level panorama from the satellite image.
The model receives $S$, the north quarter $P_N$ of the panorama and a description $c$, and generates the full panorama $P$.
Each condition supplies what the others cannot.
$S$ shows the layout around the camera in every direction but not how the place looks from the ground.
$P_N$, the $90^\circ$ view centered on north, supplies that appearance for one quarter.
$c$ adds what a view from above does not show in the other three quarters, such as facades and storefronts.
These three quarters have to agree with $S$ column by column, which makes generation the dense counterpart of the questions in \cref{sec:und}.

Each condition enters the model in the form that matches its relation to the target, and the velocity in \cref{eq:flow} is predicted as
\begin{equation}
  \hat v = f\big(x_t,\, t \mid \mathrm{ViT}(S),\, \mathrm{VAE}(P_N),\, c\big),
  \label{eq:gen}
\end{equation}
where $f$ is the model and $x_t$ holds the noisy VAE tokens of $P$.
$S$ enters only through the vision encoder, because the two views share no pixel grid and the target can relate to $S$ only through attention.
$P_N$ enters as clean VAE tokens, because its pixels coincide with the central quarter of $P$.
$c$ enters as text, and the tokens of all three conditions precede $x_t$ in the sequence, so every noisy token attends to them.
Since $c$ is text, \ours can also write it itself from $S$ and $P_N$, which \cref{sec:exp_cot} evaluates.
The loss covers every token of $P$, so the model reproduces $P_N$ and extends it to $360^\circ$.

At inference, $x_t$ starts from Gaussian noise at $t=1$ and moves to $t=0$ in Euler steps,
\begin{equation}
  x_{t-\Delta t} = x_t - \Delta t\,\tilde v, \qquad
  \tilde v = \hat v_{\varnothing} + w\,\big(\hat v - \hat v_{\varnothing}\big),
  \label{eq:sample}
\end{equation}
where $\hat v_{\varnothing}$ is the velocity of \cref{eq:gen} without the text $c$ and $w$ is the guidance scale~\cite{ho2022classifier}.
Guidance thus strengthens the description only, and both branches keep $S$ and $P_N$.

\subsection{Joint training}
\label{sec:joint}

We train both kinds of tasks together, as \cref{fig:method}b shows: every update draws equal numbers of understanding and generation samples and minimizes \cref{eq:loss}.

The two tasks interact only through shared weights, and \cref{eq:layer} shows which weights each loss reaches.
An understanding sample contains only text and ViT tokens, so $\mathcal{L}_{\mathrm{CE}}$ updates the understanding expert alone.
In a generation sample, the noisy tokens of $P$ belong to the generation expert, but their attention sum includes the tokens of $S$ and $c$, whose keys and values come from the understanding expert, so $\mathcal{L}_{\mathrm{flow}}$ updates both experts.
Both losses thus train the understanding expert and the layers that feed it, the text embedding and the ViT connector.
These shared weights are where the sparse and dense supervision of the correspondence meet, and \cref{sec:exp_abl} measures what each task contributes to the other.

Training has two stages.
Stage~1 starts from UniCoT-7B-MoT and pairs captioning with cross-view generation.
Stage~2 continues from Stage~1 and adds the questions of \cref{sec:und} to the understanding samples, while the generation data stay unchanged.
Starting every Stage~2 run from the same Stage~1 model lets \cref{sec:exp_abl} compare versions of the question data from one starting point.

\subsection{Data generation pipeline}
\label{sec:data}

\begin{table}[t]
  \caption{Training data. Captioning and cross-view generation are trained in both stages, and the five question tasks join in Stage~2. $^*$Only for fine-tuning in the supplement, with a generation sample per description.}
  \label{tab:data}
  \centering
  \small
  \begin{tabular}{@{}lllr@{}}
    \toprule
    Task & Source & Supervision & Samples \\
    \midrule
    Captioning & CVG-Text & description & 20{,}423 \\
    Orientation & CVG-Text & geometry & 20{,}000 \\
    Camera localization & CVG-Text & geometry & 9{,}820 \\
    Image retrieval & CVG-Text & geometry & 20{,}000 \\
    Attribute recognition & OmniCity & annotation & 10{,}000 \\
    Object matching & OmniCity & annotation & 10{,}000 \\
    \midrule
    Cross-view generation & CVG-Text & panorama & 20{,}523 \\
    \midrule
    Cross-view captioning$^*$ & CVG-Text & Gemini & 2{,}987 \\
    \bottomrule
  \end{tabular}
\end{table}

All training data are generated automatically from two datasets of registered satellite and street views, in four steps, and \cref{tab:data} lists the result.
The supplementary material gives the details of every step.
CVG-Text~\cite{ye2025cvgtext} provides a registered pair and a description of the panorama at every location, in Brisbane, New York and Tokyo.
OmniCity~\cite{li2023omnicity} covers New York and annotates buildings in both views, with land-use polygons in the panorama and with roof polygons and a height map in the satellite image.

\noindent\textbf{Step 1: Rewrite descriptions.}
The CVG-Text descriptions mix compass directions with egocentric phrases such as \emph{to my left}, and the viewer that these phrases imply does not always face north.
We rewrite each egocentric phrase in the wording of a viewer facing north, the view that $P_N$ shows, and add the compass direction that its own description gives it, as in \emph{to my left (west)}.
The rewritten descriptions are used for captioning and generation.

\noindent\textbf{Step 2: Derive answers.}
The answers of the three CVG-Text tasks follow from the registration: the section that holds north after a random roll of $P$, the quadrant that holds the camera in the satellite image of a nearby location, and the candidate that shows the place of the query.
The answers of the two OmniCity tasks come from its annotations.
The land-use class of a building gives its use category, and a ray cast from the camera over the height map, along the bearing of the building in the panorama, links its box in the panorama to its roof in the satellite image.

\noindent\textbf{Step 3: Build options.}
Image retrieval draws its negatives from the city of the query, so the look of a city does not reveal the answer.
Object matching places one to three of its distractor boxes where a confusable building would be, on another building of similar size or at the mirror position of the answer across the street, and draws all box sizes and positions so that the answer does not stand out.

\noindent\textbf{Step 4: Filter and balance.}
We skip panoramas whose north direction is unreliable and keep north and the camera away from section and quadrant boundaries, so a small registration error cannot change an answer.
The correct option is uniform over the option letters, the answers are balanced over the four sections and quadrants, and half of the questions use the wording of UrBench while the other half use paraphrases.
The option letter and the wording of a question therefore carry no information about its answer, and \cref{sec:exp_abl} shows what a model learns when the option boxes of object matching reveal the answer.

\section{Experiments}
\label{sec:exp}

\subsection{Setup}
\label{sec:exp_setup}

\paragraph{Benchmarks.}
We evaluate captioning and generation on the test split of CVG-Text, which holds 1{,}000 locations in each of its three cities, and the ablations of generation on 300 of them, 100 per city.
The test locations lie about 30\,m from training locations, so this split measures new panoramas in familiar neighborhoods rather than in new areas.
We evaluate understanding on the five UrBench~\cite{zhou2025urbench} tasks that our question types correspond to, on the 4{,}240 questions that include a panorama.
None of our training questions uses their locations.
Our questions exclude every location within 50\,m of an image in the UrBench orientation, camera localization or image retrieval questions, and the UrBench building questions lie in Los Angeles and in Queens, at least 4.8\,km from the nearest OmniCity training location.
Captioning and generation samples are not filtered: 2{,}396 of the 20{,}523 generation locations lie within 50\,m of such an image.
Most orientation questions show cities absent from training.

\paragraph{Metrics.}
We compare each generated region, the three quarters that the model creates, with the real one by PSNR, SSIM~\cite{wang2004ssim}, LPIPS~\cite{zhang2018lpips} and the cosine similarity of DINOv2 features~\cite{oquab2024dinov2}, and the two sets of regions by FID~\cite{heusel2017fid}.
PSNR and SSIM favor smooth outputs where the content is uncertain, so we read them together with LPIPS and DINOv2 similarity.
Captions are scored with CIDEr~\cite{vedantam2015cider}, and UrBench answers by accuracy.

\paragraph{Baselines.}
For generation we compare with the base model and with two general image generators that accept reference images, Qwen-Image-2.1~\cite{qwenimage21} and FLUX 3 Image Klein~\cite{bfl2026flux3image}, which receive the same $S$, $P_N$ and $c$ as \ours.
We add two dedicated methods with their official CVACT weights, Sat2Density~\cite{Qian_2023_Sat2Density} and Sat2Density++~\cite{Qian_2026_Sat2Densitypp}.
For understanding we compare with the base model, with Stage~1, and with the three proprietary models, five open multimodal models~\cite{qwen38,wang2025internvl35,bai2025qwen25vl,yang2026magevl,diao2026sensenovau15} and two remote sensing models~\cite{soni2025earthdial,kuckreja2024geochat} of \cref{tab:urbench}.
All baselines run zero-shot.

\paragraph{Implementation details.}
The vision encoder and the VAE stay frozen, and all other weights are trained, including both experts.
We use AdamW~\cite{loshchilov2019decoupled} with a constant learning rate of $2\times10^{-5}$ and a batch of one understanding and one generation sample per GPU, for 10k steps on 8 GPUs in Stage~1 and 7k steps on 6 GPUs in Stage~2.
Sampling uses 50 Euler steps and a guidance scale of $w=2.5$.
All quantitative results of \ours come from the same Stage~2 checkpoint, and the supplementary material gives the remaining settings and the prompts.

\subsection{Cross-view understanding}
\label{sec:exp_und}

\begin{table}[t]
  \caption{UrBench accuracy in percent. Attribute recognition, Attr., asks for the use of a building shown in the panorama, P, or in both views, S+P. All also counts its 425 questions on the number of floors. Stage~1 is our model after the first training stage, which covers captioning and generation only. $\ddagger$: longer answers are allowed, as the supplementary material describes.}
  \label{tab:urbench}
  \centering
  \footnotesize
  \setlength{\tabcolsep}{2.3pt}
  \begin{tabular}{@{}lccccccc@{}}
    \toprule
     & & & & & \multicolumn{2}{c}{Attr.} & \\
    \cmidrule(lr){6-7}
    Model & Loc. & Ret. & Ori. & Match & P & S+P & All \\
    \midrule
    Questions & 1073 & 800 & 628 & 346 & 484 & 484 & 4240 \\
    Chance & 25.0 & 25.0 & 25.0 & 25.0 & 20.0 & 20.0 & -- \\
    \midrule
    Gemini~4 Argon~\cite{google2026gemini4argon} & \textbf{76.0} & \textbf{93.1} & 84.6 & 75.4 & 71.9 & 73.6 & \textbf{78.1} \\
    GPT-6.1 Sol~\cite{openai2026gpt61sol} & 63.0 & 90.1 & 81.1 & \textbf{84.1} & 71.5 & \textbf{75.4} & 73.7 \\
    Gemini~3.8 Flash~\cite{google2026gemini38flash} & 66.1 & 89.4 & 78.2 & 53.2 & \textbf{74.2} & 73.3 & 70.7 \\
    \midrule
    Qwen3.8-27B$^\ddagger$~\cite{qwen38} & 36.8 & 70.0 & 24.4 & 46.8 & 68.8 & 69.0 & 48.1 \\
    InternVL3.5-8B~\cite{wang2025internvl35} & 29.6 & 56.8 & 26.6 & 35.0 & 67.6 & 65.1 & 41.2 \\
    Qwen2.5-VL-7B~\cite{bai2025qwen25vl} & 34.4 & 62.2 & 24.8 & 63.3 & 63.4 & 58.7 & 45.2 \\
    Mage-VL~\cite{yang2026magevl} & 31.3 & 65.1 & 25.2 & 33.8 & 68.2 & 68.6 & 44.0 \\
    SenseNova-U1.5-8B~\cite{diao2026sensenovau15} & 35.1 & 42.5 & 28.3 & 32.4 & 67.4 & 58.7 & 40.3 \\
    \midrule
    EarthDial-4B~\cite{soni2025earthdial} & 23.6 & 26.8 & 24.8 & 32.1 & 49.8 & 50.4 & 29.0 \\
    GeoChat-7B~\cite{kuckreja2024geochat} & 23.6 & 23.6 & 23.4 & 26.3 & 30.8 & 30.8 & 25.4 \\
    \midrule
    UniCoT-7B-MoT~\cite{qin2025unicot} & 34.2 & 40.6 & 25.5 & 24.9 & 70.5 & 68.0 & 38.5 \\
    Stage~1 & 32.3 & 38.6 & 28.5 & 26.9 & 66.3 & 65.5 & 37.1 \\
    \textbf{Ours} & 51.9 & 85.8 & \textbf{90.6} & 59.0 & 72.3 & 69.6 & 64.4 \\
    \bottomrule
  \end{tabular}
\end{table}

\Cref{tab:urbench} shows that the base model answers the questions that relate the two views close to chance, and that Stage~1, which trains captioning and generation only, does not change this.
With the questions of Stage~2, \ours gains 25.9 points over all questions.
The gains concentrate on the four tasks that relate the two views, led by orientation and image retrieval.
Attribute recognition asks about one building and not about a relation between the views: \ours stays at the level of the base model on the use of a building, and the number of floors, which no training question covers, remains out of reach.

The open and remote sensing models share the weakness of the base model: all seven answer the orientation questions close to chance, and the best of them is 16.3 points below \ours over all questions.
Of the tasks that our questions cover, only object matching has an open model ahead of \ours, Qwen2.5-VL-7B.
The proprietary models lead over all questions, yet \ours exceeds all three on orientation and stays within eight points of them on image retrieval and on the use of a building.
The gains also hold outside the three cities of our training data, where \ours answers 73.3\% of the camera localization, image retrieval and orientation questions correctly, against 69.4\% inside them.
Of the 628 orientation questions, 538 come from other cities, and \ours answers 91.3\% of them correctly.

\subsection{Cross-view generation}
\label{sec:exp_gen}

\begin{figure*}[t]
  \centering
  \includegraphics[width=0.96\textwidth]{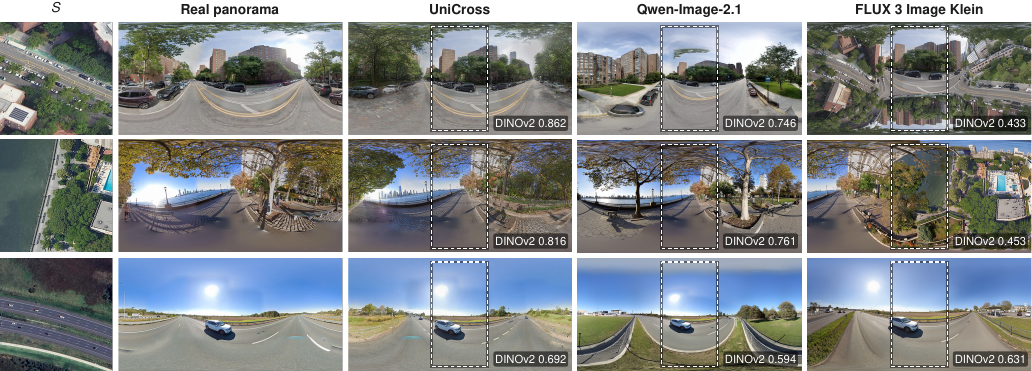}
  \caption{%
    Cross-view generation at three test locations.
    Every model receives $S$, $P_N$, marked by the dashed box, and the reference description.
    The number is the DINOv2 similarity of the generated quarters to the real panorama.
    The \ours column shows Stage~1.}
  \label{fig:qual}
\end{figure*}

\begin{table}[t]
  \caption{Cross-view generation on the 3{,}000 test locations, scored on the three generated quarters. $\dagger$: given $S$ and sky color of $P_N$.}
  \label{tab:gen}
  \centering
  \footnotesize
  \setlength{\tabcolsep}{3pt}
  \begin{tabular}{@{}lccccc@{}}
    \toprule
    Model & PSNR$\uparrow$ & SSIM$\uparrow$ & LPIPS$\downarrow$ & DINOv2$\uparrow$ & FID$\downarrow$ \\
    \midrule
    Sat2Density$^\dagger$~\cite{Qian_2023_Sat2Density} & 12.45 & \textbf{0.434} & 0.743 & 0.321 & 176.0 \\
    Sat2Density++$^\dagger$~\cite{Qian_2026_Sat2Densitypp} & 11.14 & 0.374 & 0.780 & 0.236 & 147.6 \\
    \midrule
    UniCoT-7B-MoT~\cite{qin2025unicot} & 10.85 & 0.240 & 0.721 & 0.600 & 39.0 \\
    Qwen-Image-2.1~\cite{qwenimage21} & 12.23 & 0.363 & 0.565 & 0.721 & 22.7 \\
    FLUX 3 Image Klein~\cite{bfl2026flux3image} & 12.60 & 0.335 & 0.560 & 0.685 & 31.9 \\
    \textbf{Ours} & \textbf{14.32} & 0.392 & \textbf{0.464} & \textbf{0.776} & \textbf{19.5} \\
    \bottomrule
  \end{tabular}
\end{table}

\begin{table}[t]
  \caption{Test-time changes to one input of \ours, on 300 test locations. The full input is $S$, $P_N$ and the reference description $c$, and another location is one in the same city.}
  \label{tab:gen_abl}
  \centering
  \footnotesize
  \setlength{\tabcolsep}{3pt}
  \begin{tabular}{@{}lcccc@{}}
    \toprule
    Input given to \ours & PSNR$\uparrow$ & SSIM$\uparrow$ & LPIPS$\downarrow$ & DINOv2$\uparrow$ \\
    \midrule
    $S$ of another location & 13.85 & 0.388 & 0.480 & 0.760 \\
    Without $S$ & 13.99 & 0.391 & 0.473 & 0.763 \\
    Without $P_N$ & 11.56 & 0.343 & 0.615 & 0.667 \\
    $c$ of another location & 13.69 & 0.384 & 0.488 & 0.720 \\
    Without $c$ & \textbf{14.43} & \textbf{0.406} & 0.481 & 0.730 \\
    $c$ written by \ours & 14.12 & 0.395 & 0.469 & 0.763 \\
    \midrule
    \textbf{Full input} & 14.19 & 0.391 & \textbf{0.464} & \textbf{0.779} \\
    \bottomrule
  \end{tabular}
\end{table}

\Cref{tab:gen} shows that \ours generates panoramas closer to the real ones than the general image generators in all four region metrics.
The base model, which has the architecture of \ours, is the weakest of the four models with these inputs, so the architecture alone does not explain the result.
The dedicated methods produce smooth panoramas: Sat2Density has the highest SSIM, and both fall far behind in LPIPS, DINOv2 and FID.
In \cref{tab:gen_abl}, replacing $S$ or $c$ with that of another location worsens all four region metrics, and removing $S$ or $P_N$, unseen in training, worsens LPIPS and DINOv2, so \ours uses all three inputs.

\Cref{fig:qual} shows how the generators use the satellite image.
\ours reads it as the layout of the place and keeps the double yellow line of the first street, the waterfront of the second location and the lanes of the highway.
The general generators treat it as picture content: FLUX 3 Image Klein copies it into the panorama at the first two locations, and Qwen-Image-2.1 fills the generated quarters with lawns and paths that neither view shows.

\begin{table*}[t]
  \caption{Ablation of the training data. Cap., Gen. and Q mark captions, cross-view generation and cross-view questions, and generation is scored on 300 test locations. Captioning, then generation trains the two in sequence, generation without $P_N$ uses only $S$ and $c$, and condition dropout removes one input from half of the generation samples. The last two rows differ only in their object matching questions. S$\to$P asks for the panorama box of a building marked in the satellite image, and P$\to$S for the reverse.}
  \label{tab:abl}
  \centering
  \renewcommand{\arraystretch}{0.92}
  \footnotesize
  \setlength{\tabcolsep}{4.2pt}
  \begin{tabular}{@{}l*{15}{c}@{}}
    \toprule
     & \multicolumn{3}{c}{Training data} & \multicolumn{9}{c}{UrBench} & Caption & \multicolumn{2}{c}{Generation} \\
    \cmidrule(lr){2-4}\cmidrule(lr){5-13}\cmidrule(lr){14-14}\cmidrule(l){15-16}
     & & & & & & & \multicolumn{3}{c}{Match} & \multicolumn{2}{c}{Attribute} & & & & \\
    \cmidrule(lr){8-10}\cmidrule(lr){11-12}
    Model & Cap. & Gen. & Q & Loc. & Ret. & Ori. & All & S$\to$P & P$\to$S & P & S+P & All & CIDEr$\uparrow$ & LPIPS$\downarrow$ & DINOv2$\uparrow$ \\
    \midrule
    \multicolumn{16}{@{}l}{\emph{From the base model}} \\
    Captioning only & \checkmark &  &  & 34.3 & 31.5 & 29.3 & 23.7 & 28.3 & 19.1 & 62.0 & 63.0 & 35.2 & 0.420 & -- & -- \\
    Generation only &  & \checkmark &  & -- & -- & -- & -- & -- & -- & -- & -- & -- & -- & 0.500 & 0.734 \\
    Generation without $P_N$ &  & \checkmark &  & -- & -- & -- & -- & -- & -- & -- & -- & -- & -- & 0.585 & 0.737 \\
    Captioning, then generation & \checkmark & \checkmark &  & 28.3 & 30.9 & 26.1 & 32.1 & 39.9 & 24.3 & 66.3 & 61.4 & 34.3 & 0.223 & 0.604 & 0.577 \\
    Stage~1 & \checkmark & \checkmark &  & 32.3 & 38.6 & 28.5 & 26.9 & 30.6 & 23.1 & 66.3 & 65.5 & 37.1 & 0.393 & 0.502 & 0.745 \\
    Stage~1 + condition dropout & \checkmark & \checkmark &  & 31.8 & 33.8 & 26.0 & 25.1 & 26.0 & 24.3 & 65.3 & 65.9 & 35.5 & 0.420 & 0.480 & 0.742 \\
    \midrule
    \multicolumn{16}{@{}l}{\emph{From Stage~1}} \\
    Without generation & \checkmark &  & \checkmark & 54.6 & 85.1 & 83.0 & 55.8 & 78.6 & 32.9 & 71.1 & 66.7 & 62.8 & \textbf{0.435} & -- & -- \\
    Other-building distractors & \checkmark & \checkmark & \checkmark & \textbf{56.9} & 84.4 & 87.6 & 13.3 & 15.6 & 11.0 & 65.1 & 65.3 & 60.4 & 0.434 & 0.487 & 0.755 \\
    \textbf{Ours} & \checkmark & \checkmark & \checkmark & 51.9 & \textbf{85.8} & \textbf{90.6} & \textbf{59.0} & \textbf{83.8} & \textbf{34.1} & \textbf{72.3} & \textbf{69.6} & \textbf{64.4} & 0.415 & \textbf{0.464} & \textbf{0.779} \\
    \bottomrule
  \end{tabular}
\end{table*}

\subsection{Chain-of-thought generation}
\label{sec:exp_cot}

\begin{figure*}[t]
  \centering
  \includegraphics[width=0.96\textwidth]{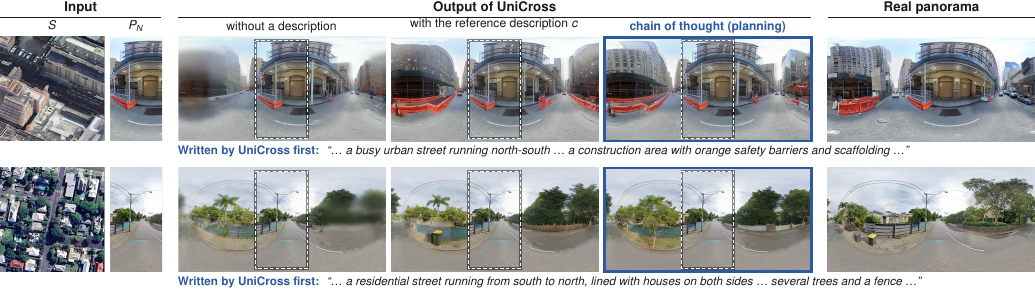}
  \caption{%
    Chain-of-thought generation at two test locations.
    In planning, \ours first writes the description excerpted below each row, and $c$ is written from the full panorama.}
  \label{fig:cot}
\end{figure*}

The reference description $c$ is written from the full panorama, while an application has only $S$ and $P_N$.
Uni-CoT~\cite{qin2025unicot} reasons in text before it generates, and \ours can write $c$ itself in the same way, with no further training.
In planning, it first describes its full surroundings from $S$ and $P_N$, a step we call cross-view captioning because three of the four directions are visible only in $S$, and then generates the panorama from this description.
Without a description, the generated quarters in \cref{tab:gen_abl} are smoother, which PSNR and SSIM favor, and lose DINOv2 similarity.
Planning recovers two thirds of this loss and comes close to $c$ in LPIPS, although cross-view captioning reaches half the CIDEr of captioning from the full panorama, so an approximate description is enough to guide generation.
In \cref{fig:cot}, planning comes close to or exceeds $c$, as at 37\% of the test locations, and without a description the quarters that $P_N$ does not show turn into blur.

A draft does not improve on planning.
In reflection, \ours describes its surroundings again from $S$, $P_N$ and a first draft and generates a new panorama, which brings no further gain because the new description stays close to the planning one.
In the inference format of Uni-CoT, planning performs like ours, while reflection edits the panorama away from the real one.
One description step thus carries the gain of the chain.
In the supplement, fine-tuning on descriptions that state only what $S$ and $P_N$ support raises UrBench accuracy to 66.9\% but leaves generation unchanged.

\subsection{Ablation studies}
\label{sec:exp_abl}

\paragraph{Joint versus single-task training.}
Each single-task run in \cref{tab:abl} sees as many samples of its task as the joint run of its stage.
Generation helps understanding: without it, the accuracy over all questions falls from 64.4\% to 62.8\% and orientation from 90.6\% to 83.0\%, both beyond the interval of a paired bootstrap over the questions.
Orientation asks for compass directions, the correspondence that generation uses in every column of the panorama.
Captioning helps generation: trained alone, generation matches the LPIPS of Stage~1 but has a DINOv2 similarity 0.011 lower, a difference that a paired bootstrap over the locations confirms.
Captioning itself does not gain from generation, as its CIDEr is no higher in the joint runs.
Training the tasks in sequence does not replace joint training: 30k generation samples after captioning halve the CIDEr and yield worse generation than a similar number from the base model.
A generator trained without $P_N$ on 28k samples comes within 0.008 of the DINOv2 similarity of Stage~1 at a far higher LPIPS, so $S$ and $c$ alone determine much of the content.
Captioning only and Stage~1 answer the cross-view questions no better than the base model, so the UrBench gains of \ours come from the questions, and from Stage~1 to \ours the caption score does not drop and both generation metrics improve.

\paragraph{Construction of the questions.}
The size and position of the option boxes of an object matching question can single out the answer without any cross-view reasoning.
The last two rows of \cref{tab:abl} compare two constructions of these questions, each trained from Stage~1 on a similar number of samples.
With distractors taken only from other annotated buildings, the correct box is the largest of the four options in half of the training questions, which is rare in UrBench.
The model trained on these questions learns this cue: it picks the largest box more often than Stage~1 does, and its matching accuracy falls below chance.
This version also has fewer matching questions, but too few questions would slow the gain, not push the accuracy below chance, which points to the cue rather than the amount of data.
Our construction removes the cue and lifts object matching well above chance, while camera localization, image retrieval and orientation, whose questions are the same in both rows, change far less.
The option boxes of UrBench themselves reveal most satellite-to-panorama answers, a cue that our questions keep, so the panorama-to-satellite direction, where \ours improves by a smaller margin, is the more direct test of matching.
The supplementary material measures these cues with a box-only classifier.

\section{Conclusion}
\label{sec:conclusion}

We presented \ours, a single model that answers cross-view questions about satellite images and street-level panoramas and generates the panorama from the satellite image.
Registered views give the correspondence between the two views in closed form, which the questions supervise at single points and generation supervises in every direction.
Trained jointly on both, \ours improves cross-view accuracy on UrBench and generation quality on CVG-Text over its base model, and each kind of task gains from the other.
One limitation is that the CVG-Text test locations lie about 30\,m from training locations, so our generation results cover new panoramas in familiar neighborhoods rather than in new cities.
In future work, we will extend \ours to more cities and to aerial and drone views.

\section*{LLM Usage Statement}
We used Claude to polish the writing of this paper.
It edited text drafted by the authors for grammar, wording and clarity, and this use affected the text of all sections.
The authors reviewed every edit and take full responsibility for the content of the paper.
For the fine-tuning experiment of the supplementary material, Gemini~4 Argon, a multimodal model developed by Google, wrote the reasoned descriptions used as training data, and the authors designed the instructions and the checks of these descriptions.

{
  \small
  \bibliographystyle{ieeenat_fullname}
  \bibliography{main}
}

\clearpage
\appendix
\setcounter{figure}{0}
\setcounter{table}{0}
\setcounter{equation}{0}
\renewcommand{\theHfigure}{supp.\arabic{figure}}
\renewcommand{\theHtable}{supp.\arabic{table}}
\renewcommand{\theHequation}{supp.\arabic{equation}}
\renewcommand{\thesection}{\Alph{section}}
\renewcommand{\thetable}{S\arabic{table}}
\renewcommand{\thefigure}{S\arabic{figure}}
\renewcommand{\theequation}{S\arabic{equation}}

\newenvironment{prompt}
  {\list{}{\leftmargin=0.8em\rightmargin=0pt\topsep=3pt\partopsep=0pt}\item\relax\footnotesize\ttfamily\raggedright}
  {\endlist}

\maketitlesupplementary

\section{Data generation details}
\label{sec:supp_data}

\begin{figure*}[!tp]
  \centering
  \includegraphics[width=0.97\textwidth]{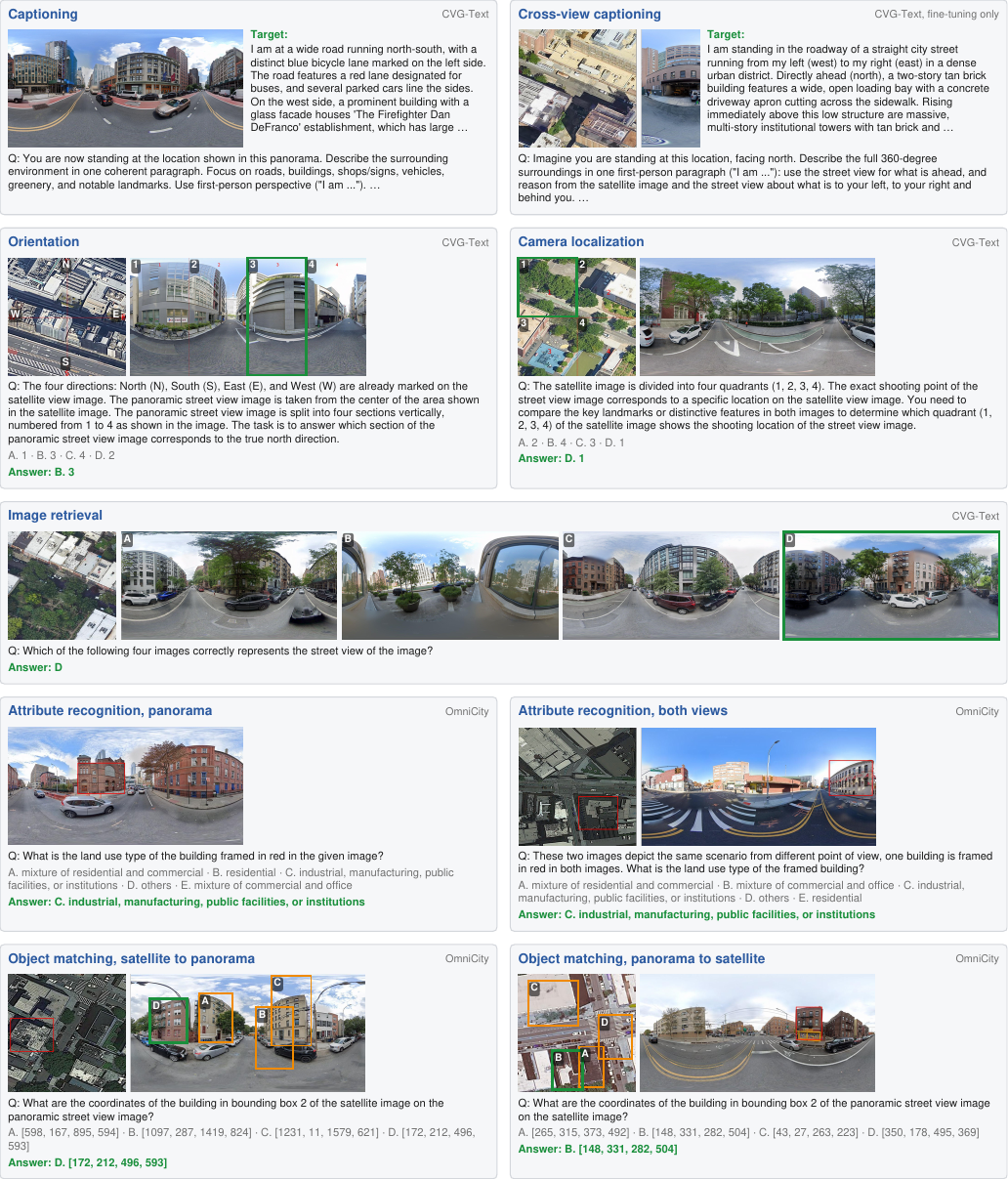}
  \caption{One training sample of every understanding task, with the images as the model receives them. The compass marks, section numbers, quadrant lines and red boxes are part of the input. The badges that repeat these marks, the option boxes of object matching and the green frames around correct answers are drawn for the reader. Each question is shown without the lines that introduce its images and without the answer format of \cref{sec:supp_prompts}. Cross-view captioning is used only in the fine-tuning of \cref{sec:supp_cotft}.}
  \label{fig:supp_questions}
\end{figure*}

This section gives the details of the four steps in \cref{sec:data} of the main paper.
\Cref{fig:supp_questions} shows one training sample of every understanding task.

\subsection{Rewriting descriptions}
\label{sec:supp_desc}

The panoramas of CVG-Text are centered on north and $P_N$ shows the view to the north, so we fix the narrator of every description to face north: north is ahead, east is to the right, south is behind and west is to the left.
Only egocentric phrases are rewritten.
Sentences that already use compass directions, such as \emph{in the north direction}, stay unchanged.

The compass direction of an egocentric phrase comes from one of two sources.
If the phrase carries a compass word, as in \emph{on the left side (south)}, this word gives the direction.
Otherwise the direction follows from the facing direction that the rest of the description implies, which is the case for about half of the egocentric phrases.
When neither source gives a direction, the phrase stays unchanged.
A rewritten phrase uses the egocentric word of a viewer facing north and states the direction after it, as in \emph{to my left (west)}.
The rewritten descriptions condition generation in training and testing and serve as the captioning references at test time.
Captioning itself is trained on the original descriptions of CVG-Text.

\subsection{Questions from CVG-Text}
\label{sec:supp_cvg}

\paragraph{Locations.}
Panoramas are $2048\times1024$ with north at the center column.
Satellite images are $512\times512$, north-up and centered on the camera, with pixels on a regular latitude and longitude grid, so the pixel of a geographic position is a linear function of its offset from the image center.
We exclude three kinds of locations: user-contributed panoramas, whose north direction is unreliable, locations whose satellite image is almost blank, such as open water, which make up about 0.7\% of the images, and locations close to a UrBench image, as \cref{sec:supp_sep} describes.

\paragraph{Orientation.}
A question shows the satellite image with the four compass directions marked, and the panorama rolled by a random offset and split into four numbered sections.
The section that holds north is drawn uniformly.
The north column is drawn uniformly inside this section, at least $5^\circ$ from both section lines, because the north of a panorama can be off by $3^\circ$ to $5^\circ$.

\paragraph{Camera localization.}
A question shows the panorama and the satellite image of another location within 80\,m, displayed at $640\times640$ and divided into four numbered quadrants.
The camera therefore does not sit at the image center.
A pair is used only if the camera lies at least 24 pixels from both quadrant lines and at most 188 pixels from the image center along each axis.

\paragraph{Image retrieval.}
A question gives a query in one view and four candidates in the other, and the two directions appear in equal numbers.
The matching satellite image is that of another location within 60\,m whenever one of them contains the camera at least 20 pixels from its border.
This moves the camera off the image center in 65\% of the questions.
The three negatives come from the city of the query, so the look of a city does not reveal the answer.
Each negative is drawn with probability 0.25 from locations 150\,m to 1.5\,km away, and otherwise from locations at least 500\,m away.

\paragraph{Format.}
The correct option is uniform over the option letters.
Half of the questions use the wording of UrBench, listed in \cref{sec:supp_prompts}, and the other half use one of two or three paraphrases per task, written without looking at UrBench questions.
Orientation and camera localization answer with the option letter and its content, such as \emph{B. 4}, and image retrieval, whose options are images, answers with the letter alone.

\subsection{Questions from OmniCity}
\label{sec:supp_omni}

\begin{table}[t]
  \caption{Mapping from the land-use classes of OmniCity to the five use options of UrBench. Buildings of the class Others are not used, so the option \emph{others} appears in every question and is never the answer.}
  \label{tab:supp_landuse}
  \centering
  \footnotesize
  \begin{tabular}{@{}p{0.45\linewidth}p{0.49\linewidth}@{}}
    \toprule
    OmniCity class & UrBench option \\
    \midrule
    1/2 Family, Walk-Up, Elevator & residential \\
    Mixed Residential/Commercial & mixture of residential and commercial \\
    Office & mixture of commercial and office \\
    Industrial/Transportation/Utility & industrial, manufacturing, public facilities, or institutions \\
    Others & not used \\
    \bottomrule
  \end{tabular}
\end{table}

\paragraph{Labels.}
OmniCity annotates every building in the panorama with a land-use polygon.
We mark a building by the bounding box of this polygon and map its land-use class onto the five use options of UrBench as in \cref{tab:supp_landuse}.
Box coordinates refer to a $2048\times1024$ panorama and a $512\times512$ satellite image, as in UrBench.

\paragraph{Linking a building across views.}
Questions that show a building in both views need its box in the satellite image.
We cast a ray from the camera over the height map along the bearing of the center of the panorama box, take the first building it hits, and use the box of the roof polygon that overlaps this building most, with an overlap of at least 0.4 in IoU.
The link is kept only if the building covers at least 80\% of the azimuth range of the panorama box and if the elevation angle of its roof, computed from its height and distance, lies within $10^\circ$ of the top edge of the box.
In a check on 167 pairs, this test accepts 99\% of the true links and 6\% of random other buildings.

\paragraph{Attribute recognition.}
Half of the 10{,}000 questions show the building in the panorama alone, and the other half show it in both views.
The panorama is rolled so that its center column faces north, as in CVG-Text.
The questions that show the panorama alone are balanced over the use classes.

\paragraph{Object matching.}
Object matching uses buildings whose panorama box spans at least $25^\circ$ of azimuth, for which the link across views is most reliable.
Its 10{,}000 questions, split evenly between the two directions, are built in four steps.
\begin{enumerate}
  \item The panorama keeps its capture heading, with the image center facing the driving direction, as in UrBench.
        North lies within $30^\circ$ of the image center in 25\% of our panoramas and in 22\% of those of UrBench.
  \item The satellite crop is chosen for each question so that the correct roof lies 165 to 235 pixels from the image center, while the roof stays complete and the crop is enlarged by at most 2.7 times.
        The median distance is 169 pixels, against 187 in UrBench.
  \item Each question has up to three hard distractors, and the other distractors are random boxes as in UrBench.
        Of the 10{,}000 questions, 5{,}014 have one hard distractor, 2{,}952 have two, 2{,}026 have three, and 8 have none.
        A hard distractor is either another annotated building of similar size, in the same height band of the panorama or at a similar distance from the camera in the satellite image, or the correct box mirrored about the camera: across the street, along the street, or both.
        A mirrored box keeps its distance from the camera and its angle to the street.
  \item The size, aspect ratio and position noise of every generated box are drawn around a hidden reference box rather than around the correct box, so these properties do not separate the correct box from the distractors.
        Generated boxes in the panorama stand on their bottom edge, like a building on the ground.
        Boxes taken from annotations receive a jitter with a standard deviation of 4 pixels, which removes a cue in the coordinates: the annotations have half-pixel precision, so every coordinate of an annotated box is odd in the $2048\times1024$ frame.
\end{enumerate}

\paragraph{Earlier versions.}
\Cref{tab:supp_boxcue} compares this construction with two earlier ones, and \cref{tab:abl} of the main paper trains a model on the first of them.
\emph{Other buildings} has 3{,}000 questions whose three distractors are other annotated buildings, with the smallest satellite crop that holds the roof.
The correct box is then the largest in 50\% of the questions and, when the answer is a roof, the box closest to the image center in 67\%, against 7\% and 6\% in UrBench.
\emph{+ random boxes} has 10{,}000 questions with zero to three distractors from other annotated buildings.
The other distractors are copies of the correct box, scaled by a factor between 0.8 and 1.2 and moved to a random position, and the ranks of the correct box by area and by distance to the image center are uniform over the four options.
Both earlier versions roll the panorama so that north is at its center.
The model of \cref{tab:abl} trained on \emph{Other buildings} sees fewer matching questions than \ours and a similar number of samples of each kind, as \cref{tab:supp_runs} lists.

\begin{table}[t]
  \caption{Box cues in object matching. A classifier sees only the coordinates of the four option boxes. Own set gives its accuracy in percent under five-fold cross-validation on each training set, and UrBench its accuracy when it is trained on the set and applied to UrBench. S$\to$P asks for the panorama box of a building marked in the satellite image, and P$\to$S the reverse. \#Q counts the matching questions of each set. Chance is 25\%, and under the same cross-validation on UrBench itself the classifier reaches 96\% and 71\%.}
  \label{tab:supp_boxcue}
  \centering
  \footnotesize
  \setlength{\tabcolsep}{3pt}
  \begin{tabular}{@{}lrcccc@{}}
    \toprule
     & & \multicolumn{2}{c}{Own set} & \multicolumn{2}{c}{UrBench} \\
    \cmidrule(lr){3-4}\cmidrule(l){5-6}
    Distractors & \#Q & S$\to$P & P$\to$S & S$\to$P & P$\to$S \\
    \midrule
    Other buildings & 3k & 47 & 81 & 46 & 8 \\
    + random boxes & 10k & 91 & 79 & 84 & 13 \\
    \textbf{Ours} & 10k & 66 & 70 & 90 & 23 \\
    \bottomrule
  \end{tabular}
\end{table}

\paragraph{Box cues.}
We measure the cues in the option boxes with a gradient-boosting classifier that sees only the coordinates of the four option boxes, and \cref{tab:supp_boxcue} gives its accuracy.
With distractors taken only from other annotated buildings, the boxes alone answer 81\% of the panorama to satellite questions, but the same cue answers only 8\% on UrBench, far below chance.
On UrBench, the model trained on these questions picks the largest option box in 36.2\% of the matching questions, against 24.9\% for Stage~1 and 20.3\% for \ours, while the correct box is the largest in 7\%.
Over its five checkpoints, its object matching accuracy on UrBench ranges from 13.3\% to 25.4\%, below the 26.9\% of Stage~1, while \ours reaches 59.0\%.
Random boxes with balanced area and distance ranks remove the cue of the largest box, but they make the satellite to panorama answers easier to read, 91\%, because random boxes fall on the sky or the road.
Their panorama to satellite cue still points the wrong way on UrBench, 13\%, because the crops place the correct roof closer to the image center than UrBench does.
Our construction lowers the cues on its own data to 66\% and 70\% and brings the panorama to satellite cue on UrBench to chance, 23\%.
The UrBench boxes themselves reveal 96\% of the satellite to panorama answers, because the correct box sits on a facade near the horizon while random distractors often do not, and the same cue holds in our data, which transfer it at 90\%.
Satellite to panorama accuracy therefore mixes matching with box position, and the panorama to satellite direction is the more direct test of matching.

\begin{table}[t]
  \caption{Accuracy in percent of two rules that answer object matching from the option boxes alone, for satellite to panorama and panorama to satellite questions. Chance is 25\%.}
  \label{tab:supp_rules}
  \centering
  \footnotesize
  \setlength{\tabcolsep}{3pt}
  \begin{tabular}{@{}lccc@{}}
    \toprule
    Rule & UrBench & + random boxes & Ours \\
    \midrule
    Box closest to the mean size & 51 / 47 & 37 / 34 & 32 / 28 \\
    Box with the most odd coordinates & 26 / 22 & 71 / 29 & 25 / 22 \\
    \bottomrule
  \end{tabular}
\end{table}

\paragraph{Remaining cues.}
\Cref{tab:supp_rules} shows that two simple rules answer our questions close to chance.
The classifier of \cref{tab:supp_boxcue} still answers 66\% and 70\% of them from the boxes alone, mainly because the random boxes can be ruled out by their position.
With one, two and three hard distractors, it answers 75\%, 65\% and 54\% of the satellite to panorama questions and 73\%, 67\% and 65\% of the panorama to satellite questions.

\subsection{Separation from the evaluation sets}
\label{sec:supp_sep}

The questions from CVG-Text exclude every location within 50\,m of an image in the UrBench orientation, camera localization or image retrieval questions.
The questions from OmniCity exclude every panorama within 50\,m of a UrBench cross-view image and within 100\,m of a CVG-Text test location in New York.
Captioning and generation samples are not filtered: 2{,}396 of the 20{,}523 generation locations lie within 50\,m of such an image.
The UrBench object matching questions lie in Los Angeles.
The UrBench attribute recognition questions lie in Queens, at least 4.8\,km from the nearest OmniCity training location and 13.5\,km from the nearest CVG-Text training location in New York.
The official split of CVG-Text interleaves training and test locations about 30\,m apart, so its test set measures new panoramas in familiar neighborhoods.

\paragraph{Evaluation questions.}
Of the UrBench questions on the five tasks, we keep those that include a panorama, which removes 484 attribute recognition questions on satellite images alone and leaves 4{,}240 questions, and we release their IDs.
The attribute recognition questions ask either for the use of a building or for its number of floors.
No training question covers the number of floors, whose answers are integers, so \cref{tab:urbench} of the main paper gives no column for the 425 questions on the number of floors, and its column All includes them.
Over the other 3{,}815 questions, \ours answers 70.9\% correctly and the base model 42.1\%.

\paragraph{Cities.}
The orientation images of UrBench follow the file naming of CVG-Text, which points to the same capture pipeline, but most of them show cities outside our training data, such as Sydney, Philadelphia, Singapore, Berlin and Paris.
The images of the camera localization, image retrieval and orientation questions carry coordinates, which place 555 of these 2{,}501 questions in our training cities and 1{,}946 in other cities.
\ours answers 69.4\% of the former and 73.3\% of the latter correctly, against 34.2\% and 34.0\% for the base model.
Of the 628 orientation questions, 538 come from other cities, and \ours answers 91.3\% of them correctly.

\section{Training and sampling details}
\label{sec:supp_train}

\begin{table}[t]
  \caption{Training and sampling settings. Values that differ between the two stages are given as Stage~1 / Stage~2.}
  \label{tab:supp_hparams}
  \centering
  \footnotesize
  \begin{tabular}{@{}ll@{}}
    \toprule
    Setting & Value \\
    \midrule
    Optimizer & AdamW, $\beta_1=0.9$, $\beta_2=0.95$, $\epsilon=10^{-15}$ \\
    Weight decay & 0 \\
    Learning rate & $2\times10^{-5}$, constant after 100 warm-up steps \\
    Gradient clipping & norm 1.0 \\
    Loss weights & 1 for $\mathcal{L}_{\mathrm{CE}}$ and for $\mathcal{L}_{\mathrm{flow}}$ \\
    Dropped conditions & none \\
    Training timestep & $t=\mathrm{sigmoid}(u)$, $u\sim\mathcal{N}(0,1)$ \\
    Frozen weights & vision encoder, VAE \\
    GPUs & 8 / 6 \\
    Samples per GPU & 1 understanding and 1 generation \\
    Steps & 10k / 7k \\
    Tokens per sequence & at most 12{,}288 / 16{,}500 \\
    \midrule
    Understanding images & longer side up to 980 pixels \\
    $S$ in generation & longer side up to 518 pixels \\
    $P_N$ & $256\times512$, 512 VAE tokens \\
    $P$ & $1024\times512$, 2{,}048 VAE tokens \\
    \midrule
    Sampler & 50 Euler steps \\
    Guidance scale $w$ & 2.5 \\
    Timestep shift & $t\mapsto 3t/(1+2t)$ \\
    \bottomrule
  \end{tabular}
\end{table}

\paragraph{Sequences.}
An understanding sample is the sequence of its images, the instruction and the answer.
A generation sample is the sequence $[S, P_N, c, P]$, with $c$ placed inside the instruction of \cref{sec:supp_prompts}.
Training always gives both images.
In the tests without $P_N$ and in the fine-tuning of \cref{sec:supp_cotft}, the sample is the sequence $[S, c, P]$, and the instruction asks for the whole panorama from $S$ and $c$.
In the tests without $S$, it is the sequence $[P_N, c, P]$.

\paragraph{Batches.}
Each GPU processes one sequence that holds one understanding sample and one generation sample.
The attention mask is block-diagonal over the two samples, so neither attends to the other, as the mask in \cref{fig:method}b of the main paper shows.
This fixed composition gives every update equal numbers of samples of the two kinds.
Understanding samples are drawn in proportion to dataset size, which in Stage~2 gives 23\% captions, 22\% orientation, 11\% camera localization, 22\% image retrieval, 11\% attribute recognition and 11\% object matching questions.
Filling sequences to a token budget alone would tie the mix to sample length, since an image retrieval question with five images takes about 12k tokens and a generation sample about 4.2k.
Training uses fully sharded data parallelism, and \cref{tab:supp_hparams} lists the settings.

\begin{table}[t]
  \caption{Accuracy in percent of the Stage~2 checkpoints on validation questions that belong to no test set of the paper.}
  \label{tab:supp_val}
  \centering
  \footnotesize
  \begin{tabular}{@{}lccc@{}}
    \toprule
    Step & CVG-Text & OmniCity & All \\
    \midrule
    Questions & 858 & 400 & 1{,}258 \\
    \midrule
    1k & 60.6 & 55.5 & 59.0 \\
    2k & 67.0 & 57.5 & 64.0 \\
    3k & 73.3 & 62.3 & 69.8 \\
    4k & 76.6 & 65.5 & 73.1 \\
    5k & 79.4 & 66.2 & 75.2 \\
    6k & 77.7 & 65.0 & 73.7 \\
    7k & 83.6 & \textbf{68.5} & \textbf{78.8} \\
    8k & 80.5 & 64.2 & 75.4 \\
    9k & \textbf{85.1} & 65.2 & \textbf{78.8} \\
    10k & 82.6 & 65.0 & 77.0 \\
    \bottomrule
  \end{tabular}
\end{table}

\paragraph{Checkpoint.}
All results of \ours come from the Stage~2 checkpoint at 7k steps, and we confirm this choice on validation questions.
The pipeline of \cref{sec:supp_cvg} builds 858 orientation, camera localization and image retrieval questions at test locations of CVG-Text, none of which is a UrBench question.
OmniCity adds 300 attribute recognition and 100 object matching questions on panoramas that are not used in training and are separated from the evaluation sets as in \cref{sec:supp_sep}.
\Cref{tab:supp_val} gives the accuracy of the ten saved checkpoints.
The checkpoints at 7k and 9k steps share the highest accuracy over all validation questions, and the one at 7k steps is the best on the OmniCity questions, so we keep it.
Generation has no validation set of its own, because every training location is a generation target, so the checkpoint is chosen on the questions alone.

\paragraph{Sampling.}
The model encodes $S$, $P_N$ and the instruction once and reuses them in every step.
The 50 timesteps are spaced uniformly from 1 to 0 and then shifted as in \cref{tab:supp_hparams}, which places more steps at high noise.
After the guidance of \cref{eq:sample} of the main paper, the guided velocity is rescaled as in BAGEL~\cite{deng2025bagel},
\begin{equation}
  \tilde v \leftarrow \tilde v \cdot \min\!\Big(1,\ \frac{\lVert \hat v\rVert_2}{\lVert \tilde v\rVert_2}\Big),
  \label{eq:supp_renorm}
\end{equation}
with both norms taken over all target tokens, so guidance changes the direction of the velocity but does not increase its norm.
The FLUX decoder maps the final latents to pixels.
Answers and captions are decoded greedily.

\paragraph{Baselines.}
UniCoT-7B-MoT uses the sampler above.
Qwen-Image-2.1 and FLUX 3 Image Klein receive the generation instruction of \cref{sec:supp_prompts} without changes, with $S$ and $P_N$ as reference images, and generate at $1024\times512$.
Qwen-Image-2.1 runs 40 steps, and FLUX 3 Image Klein runs 16 steps with its prompt upsampler.

Sat2Density~\cite{Qian_2023_Sat2Density} and Sat2Density++~\cite{Qian_2026_Sat2Densitypp} run with their official checkpoints trained on CVACT~\cite{liu2019lending} and are not trained on CVG-Text.
Neither model has an input for a description or for the pixels of $P_N$.
Each receives $S$ and the color histogram of the sky in $P_N$, which sets the illumination of its panorama.
We crop $S$ around the camera to a square of 40.2\,m, the ground coverage of the CVACT satellite images, and resize it to $256\times256$.
Both models generate at $512\times128$, and their panoramas are resized to $1024\times512$ with bicubic interpolation before scoring.

The proprietary models of \cref{tab:urbench} of the main paper are Gemini~4 Argon, GPT-6.1 Sol and Gemini~3.8 Flash.
Four open models are general: Qwen3.8-27B~\cite{qwen38}, InternVL3.5-8B~\cite{wang2025internvl35}, Mage-VL~\cite{yang2026magevl} and Qwen2.5-VL-7B~\cite{bai2025qwen25vl}, which shares the language model family and size of our base model.
SenseNova-U1.5-8B~\cite{diao2026sensenovau15} is a unified model like ours, and EarthDial-4B~\cite{soni2025earthdial} and GeoChat-7B~\cite{kuckreja2024geochat} are remote sensing models.
All baselines run zero-shot.
The open models receive every UrBench question with the text and the images that \ours receives, in the same order.
They decode greedily and write at most 20 tokens, and one parser extracts the chosen option from the answers of all models.
Each model preprocesses images in its own official way.
GeoChat accepts a single image, so the images of a question are placed on one square canvas and labelled with their index.
SenseNova-U1.5-8B runs with its thinking mode turned off, through the prefix that its own chat template inserts for this setting.
Qwen3.8-27B begins 985 of its answers, 23\%, with an analysis that reaches the limit of 20 tokens before it names an option, mostly on attribute recognition and camera localization.
For these questions alone we raise the limit to 2{,}048 tokens and read the final answer that the analysis states.
The 201 analyses that still reach the limit, 4.7\% of all questions, count as wrong.
With the limit of 20 tokens for every question, its accuracy over all questions is 36.6\% instead of 48.1\%.

\section{Additional results on captioning and generation}
\label{sec:supp_more}

\paragraph{Test locations.}
The test set of CVG-Text holds 3{,}000 locations.
The main paper scores \cref{tab:gen} on all of them, and \cref{tab:gen_abl}, the chains of \cref{sec:exp_cot} and the generation columns of \cref{tab:abl} on 300 of them, 100 per city, which we call the 300-location subset.
This supplement reports these results on all 3{,}000 locations with the same prompts and seeds, and the findings are the same.
Scores on the full set are slightly lower, with a DINOv2 similarity of 0.776 for \ours against 0.779 on the subset.
Two comparisons were run on the subset only and name it: the inference format of Uni-CoT in \cref{tab:supp_cot_format} and the sequential run in \cref{sec:supp_abl}.

\subsection{Captioning}
\label{sec:supp_caption}

\begin{table}[t]
  \caption{Captioning on the 3{,}000 test locations of CVG-Text, scored against the rewritten reference descriptions. The four upper models run zero-shot.}
  \label{tab:supp_caption}
  \centering
  \footnotesize
  \setlength{\tabcolsep}{3pt}
  \begin{tabular}{@{}lcccc@{}}
    \toprule
    Model & BLEU-4$\uparrow$ & ROUGE-L$\uparrow$ & CIDEr$\uparrow$ & BERTScore$\uparrow$ \\
    \midrule
    UniCoT-7B-MoT~\cite{qin2025unicot} & 0.069 & 0.263 & 0.065 & 0.676 \\
    InternVL3.5-8B~\cite{wang2025internvl35} & 0.086 & 0.288 & 0.086 & 0.696 \\
    Mage-VL~\cite{yang2026magevl} & 0.076 & 0.268 & 0.044 & 0.683 \\
    Qwen3.8-27B~\cite{qwen38} & 0.048 & 0.244 & 0.023 & 0.671 \\
    \midrule
    Stage~1 & 0.234 & 0.391 & 0.393 & 0.741 \\
    \textbf{Ours} & \textbf{0.236} & \textbf{0.392} & \textbf{0.415} & \textbf{0.743} \\
    \bottomrule
  \end{tabular}
\end{table}

\Cref{tab:supp_caption} compares captioning with the base model and three open multimodal models.
Besides CIDEr, it reports BLEU-4~\cite{papineni2002bleu}, ROUGE-L~\cite{lin2004rouge} and BERTScore~\cite{zhang2020bertscore}.
Every model receives the panorama and the captioning prompt of \cref{sec:supp_prompts}, which contains one description in the style of the references.
The zero-shot models still stay below 0.09 in CIDEr, because these scores reward the wording of the reference descriptions, which only the trained models have seen.
BERTScore depends less on the wording and separates the two groups by a smaller margin.
From Stage~1 to \ours no score drops, so the questions of Stage~2 do not cost captioning.

\subsection{Distribution metrics of generation}
\label{sec:supp_kid}

\begin{table}[t]
  \caption{FID and KID of cross-view generation on the 3{,}000 test locations. $\dagger$: given $S$ and the sky color of $P_N$.}
  \label{tab:supp_kid}
  \centering
  \footnotesize
  \begin{tabular}{@{}lcc@{}}
    \toprule
    Model & FID$\downarrow$ & KID$\times10^3\downarrow$ \\
    \midrule
    Sat2Density$^\dagger$~\cite{Qian_2023_Sat2Density} & 176.0 & 183.23 \\
    Sat2Density++$^\dagger$~\cite{Qian_2026_Sat2Densitypp} & 147.6 & 149.70 \\
    \midrule
    UniCoT-7B-MoT~\cite{qin2025unicot} & 39.0 & 23.32 \\
    Qwen-Image-2.1~\cite{qwenimage21} & 22.7 & 9.87 \\
    FLUX 3 Image Klein~\cite{bfl2026flux3image} & 31.9 & 18.45 \\
    Stage~1 & 30.2 & 18.24 \\
    \textbf{Ours} & \textbf{19.5} & \textbf{8.34} \\
    \bottomrule
  \end{tabular}
\end{table}

FID and KID~\cite{binkowski2018kid} are computed on the generated region.
The east, south and west quarters of a panorama are joined in this order into one image of $768\times512$ pixels, and the reference set holds the same region of the real panoramas at the same 3{,}000 locations.
\Cref{tab:supp_kid} shows that KID ranks the models as FID does, with \ours first and Qwen-Image-2.1 second.

\subsection{Inputs on the full test set}
\label{sec:supp_inputs}

\begin{table}[t]
  \caption{Test-time changes to one input of \ours on all 3{,}000 test locations, as in \cref{tab:gen_abl} of the main paper.}
  \label{tab:supp_inputs}
  \centering
  \footnotesize
  \setlength{\tabcolsep}{2.5pt}
  \begin{tabular}{@{}lccccc@{}}
    \toprule
    Input given to \ours & PSNR$\uparrow$ & SSIM$\uparrow$ & LPIPS$\downarrow$ & DINOv2$\uparrow$ & FID$\downarrow$ \\
    \midrule
    $S$ of another location & 13.97 & 0.389 & 0.477 & 0.759 & 20.1 \\
    Without $S$ & 14.13 & 0.392 & 0.472 & 0.758 & 20.2 \\
    Without $P_N$ & 11.61 & 0.343 & 0.616 & 0.663 & 20.2 \\
    $c$ of another location & 13.81 & 0.384 & 0.487 & 0.718 & 19.0 \\
    Without $c$ & \textbf{14.58} & \textbf{0.407} & 0.481 & 0.724 & 38.0 \\
    $c$ written by \ours & 14.23 & 0.395 & 0.468 & 0.757 & 22.3 \\
    \midrule
    \textbf{Full input} & 14.32 & 0.392 & \textbf{0.464} & \textbf{0.776} & 19.5 \\
    \bottomrule
  \end{tabular}
\end{table}

\Cref{tab:supp_inputs} repeats the test-time changes of \cref{tab:gen_abl} of the main paper on all 3{,}000 test locations, with the same prompts and seeds.
The results agree with those of the main paper.
Replacing $S$ or $c$ with that of another location worsens all four region metrics, and removing $S$ or $P_N$ worsens LPIPS and DINOv2 similarity.
A paired bootstrap over the locations confirms every difference in LPIPS and in DINOv2 similarity.
With its own satellite image, a panorama is closer to the real one than with the satellite image of another location at 65\% of the locations in DINOv2 similarity and at 73\% in LPIPS.
With its own description, the shares are 79\% and 75\%.

FID does not respond when $S$ or $P_N$ is replaced or removed or when $c$ is replaced: it stays between 19.0 and 20.2.
It compares the set of generated regions with the set of real ones, and a panorama generated from the inputs of another location in the same city still shows a street of this city.
FID rises to 38.0 without a description and is 22.3 with the description that \ours writes.
We therefore use FID to compare models and the region metrics to compare inputs.

\subsection{Qualitative results}
\label{sec:supp_qual}

\begin{figure*}[t]
  \centering
  \includegraphics[width=\textwidth]{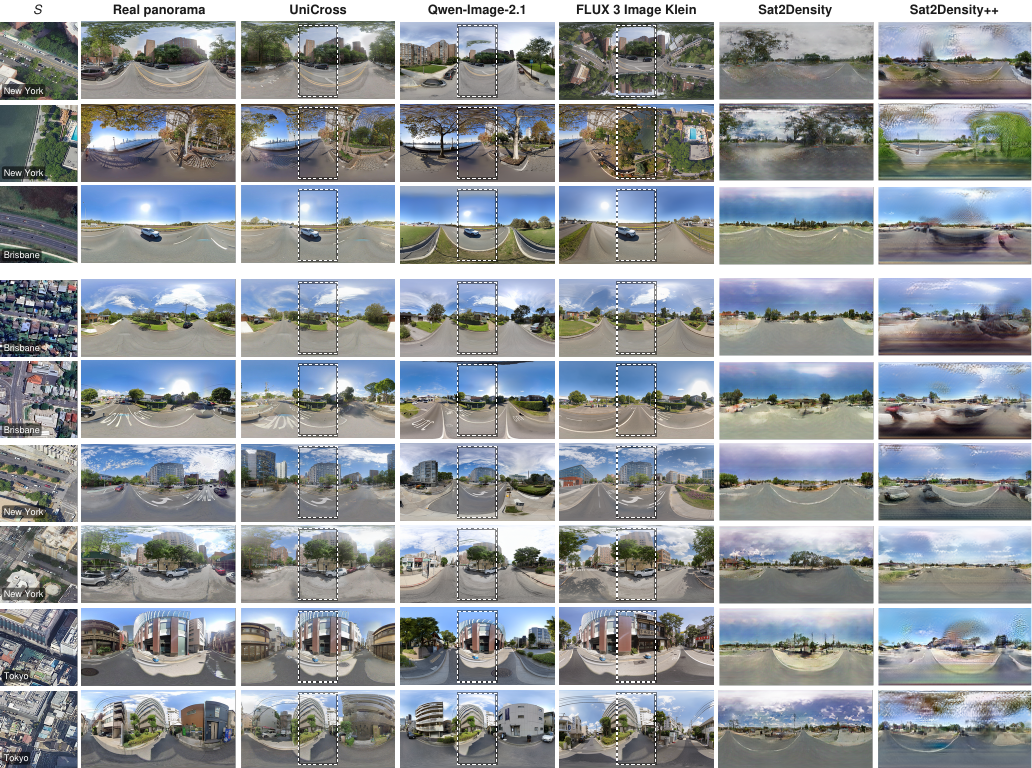}
  \caption{Cross-view generation with the models of \cref{tab:gen} of the main paper. The first three rows are the locations of \cref{fig:qual} of the main paper, and the other six are drawn at random, two per city. \ours is the Stage~2 checkpoint of all tables. The dashed box marks $P_N$ in the panoramas of the models that receive it.}
  \label{fig:supp_gen}
\end{figure*}

\begin{figure*}[t]
  \centering
  \includegraphics[width=\textwidth]{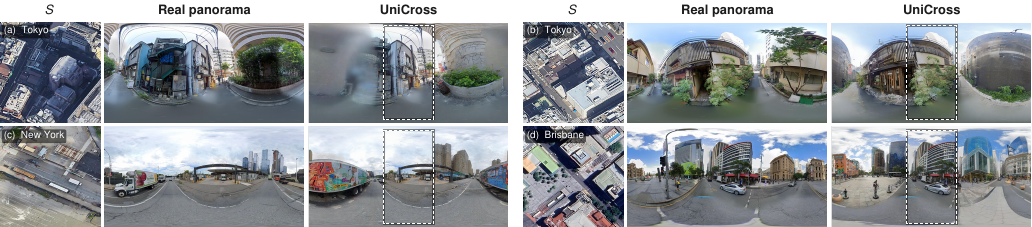}
  \caption{Failure cases of \ours: four of the 30 test locations with its lowest DINOv2 similarity.}
  \label{fig:supp_fail}
\end{figure*}

\paragraph{More locations.}
\Cref{fig:supp_gen} shows the panoramas of all models of \cref{tab:gen} of the main paper.
Its first three rows are the locations of \cref{fig:qual} of the main paper, whose \ours column shows Stage~1, and here \ours is the Stage~2 checkpoint of all tables.
The other six rows are drawn at random, two per city.
The observations of the main paper hold for this checkpoint.
\ours keeps the layout that the satellite image shows, FLUX 3 Image Klein copies the satellite image into the panorama at the first two locations, and Qwen-Image-2.1 adds lawns and buildings that neither view shows.
Sat2Density and Sat2Density++ produce a road and a horizon without the buildings of the place.
At the random locations the general generators come closer to \ours.
Over the 3{,}000 test locations, \ours has the higher DINOv2 similarity at 78\% of the locations against Qwen-Image-2.1 and at 84\% against FLUX 3 Image Klein.

\paragraph{Failure cases.}
\Cref{fig:supp_fail} shows four of the 30 test locations where \ours has the lowest DINOv2 similarity.
Of these 30 locations, 27 lie in Tokyo, many of them in lanes, parks and squares and not on a road.
In (a) the camera stands in a covered lane, and the generated quarters to the west dissolve into blur.
In (b) \ours replaces the houses of a narrow lane with a blank curved wall.
In (c) the description names a truck with a colorful advertisement, and \ours renders it far larger than it is.
In (d), a downtown crossing, the generated buildings are plausible but differ from those of the place.

\section{Chain-of-thought generation}
\label{sec:supp_cot}

This section gives the chains and the measurements behind \cref{sec:exp_cot} of the main paper.
The chains of \ours are scored on all 3{,}000 test locations, and only the comparison with the inference format of Uni-CoT in \cref{tab:supp_cot_format} uses the 300-location subset of \cref{sec:supp_more}.

\begin{table}[t]
  \caption{Chain-of-thought generation with \ours on all 3{,}000 test locations. Each row gives the description that \ours generates from or the chain that produces the panorama, and the reference description of the last row is written from the full panorama. PSNR, LPIPS and DINOv2 cover the three generated quarters, and the last column gives the PSNR of the given quarter $P_N$.}
  \label{tab:supp_cot}
  \centering
  \footnotesize
  \setlength{\tabcolsep}{4pt}
  \begin{tabular}{@{}lcccc@{}}
    \toprule
    Description or chain & PSNR$\uparrow$ & LPIPS$\downarrow$ & DINOv2$\uparrow$ & $P_N$ PSNR$\uparrow$ \\
    \midrule
    Empty description & \textbf{14.58} & 0.481 & 0.724 & \textbf{28.19} \\
    Planning & 14.23 & 0.468 & 0.757 & 28.06 \\
    Reflection & 14.24 & 0.469 & 0.757 & 28.06 \\
    \textbf{Reference description} & 14.32 & \textbf{0.464} & \textbf{0.776} & 28.06 \\
    \bottomrule
  \end{tabular}
\end{table}

\begin{figure*}[t]
  \centering
  \includegraphics[width=\textwidth]{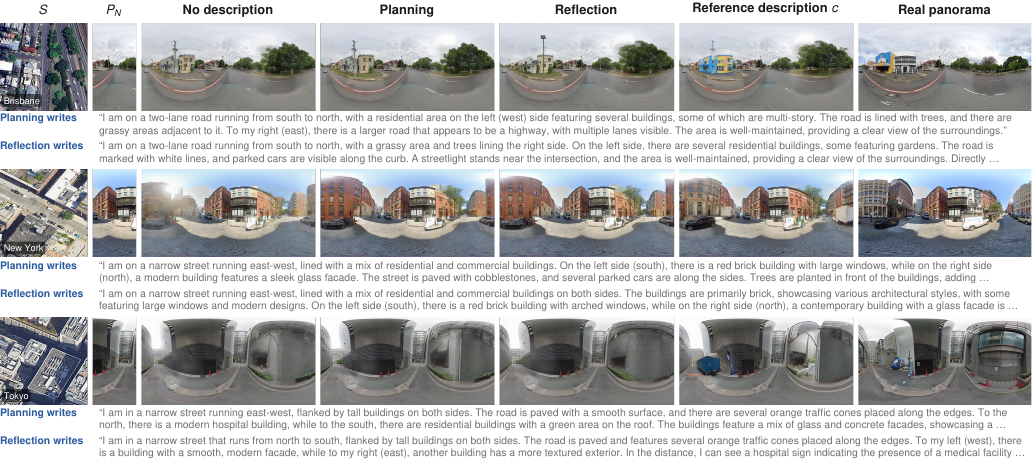}
  \caption{Chain-of-thought generation at one test location per city, drawn at random: generation without a description, the two chains of \ours and generation from the reference description, with the descriptions that the chains write. Every text is cut after two lines.}
  \label{fig:supp_cot}
\end{figure*}

\paragraph{Chains.}
We test two chains at inference time, and neither needs training.
In planning, \ours first describes its full surroundings from $S$ and $P_N$, with an instruction to take the view to the north from $P_N$ and the other directions from $S$, and then generates the panorama from this description.
\Cref{fig:cot} of the main paper compares planning with generation without a description and with the reference description.
In reflection, \ours first generates a draft with an empty description, then describes its surroundings again from $S$, $P_N$ and the draft, and generates a new panorama from the new description.
No training sample asks for cross-view captioning, so each description step relies on the captioning of \cref{sec:und} of the main paper, each generation step follows \cref{sec:gen}, and all panoramas of a location share one seed.
\Cref{tab:supp_cot} gives the results, \cref{sec:supp_prompts} the prompts, and \cref{fig:supp_cot} the panoramas of both chains at one test location per city.

\paragraph{Cross-view captioning.}
Scored against the rewritten reference descriptions, cross-view captioning from $S$ and $P_N$ reaches a CIDEr of 0.210, against 0.415 for captioning from the full panorama.
Planning still covers 63\% of the distance in DINOv2 similarity from the empty description to the reference description and comes close to the reference description in LPIPS, so an approximate description of the directions that $P_N$ does not show is enough to guide generation.

\paragraph{Stage~1.}
With the Stage~1 model, DINOv2 similarity rises from 0.676 with an empty description to 0.722 with planning, against 0.741 with the reference description.

\paragraph{Smoothness.}
We measure smoothness by the mean intensity gradient, the mean absolute difference between neighboring gray values on a scale from 0 to 255, summed over the horizontal and the vertical direction and averaged over the generated quarters at $1024\times512$.
It is 10.6 with an empty description, 12.7 with planning and 14.2 in the real panoramas.
PSNR favors smooth outputs, which explains why it is highest for the empty description.

\paragraph{Where planning helps.}
Planning exceeds the empty description in DINOv2 similarity at 72\% of the locations.
We sort the locations by their similarity under the empty description.
Planning raises the similarity by 0.080 on the quarter of locations with the lowest values and leaves it unchanged on the quarter with the highest.

\paragraph{Reflection.}
Reflection equals planning in DINOv2 similarity, and a paired bootstrap over the locations with 2{,}000 resamples does not separate the two chains.
Reflection is the better of the two at half of the locations, and the token F1 between its new description and the planning one is 0.69.
The new description thus stays close to the planning one, and the draft reaches the final panorama only through this description.

\begin{table}[t]
  \caption{The two chains with our prompts and in the inference format of Uni-CoT~\cite{qin2025unicot}. \ours produces every row, and only the format of the chain differs. Unlike \cref{tab:supp_cot}, which covers all 3{,}000 test locations, this table covers only the 300-location subset of \cref{tab:gen_abl} of the main paper, and all four rows are scored on these locations. The planning row of our format therefore equals the row $c$ written by \ours of \cref{tab:gen_abl}. The columns are those of \cref{tab:supp_cot}, and bold marks the better format of each chain.}
  \label{tab:supp_cot_format}
  \centering
  \footnotesize
  \setlength{\tabcolsep}{3.5pt}
  \begin{tabular}{@{}llcccc@{}}
    \toprule
    Chain & Format & PSNR$\uparrow$ & LPIPS$\downarrow$ & DINOv2$\uparrow$ & $P_N$ PSNR$\uparrow$ \\
    \midrule
    Planning & Uni-CoT & \textbf{14.14} & 0.471 & 0.758 & \textbf{28.04} \\
    Planning & \textbf{Ours} & 14.12 & \textbf{0.469} & \textbf{0.763} & 28.03 \\
    \midrule
    Reflection & Uni-CoT & 13.30 & 0.537 & 0.682 & 18.86 \\
    Reflection & \textbf{Ours} & \textbf{14.10} & \textbf{0.469} & \textbf{0.759} & \textbf{28.03} \\
    \bottomrule
  \end{tabular}
\end{table}

\paragraph{Inference format of Uni-CoT.}
The two chains above use our own prompts.
We also run both with \ours in the inference format of Uni-CoT~\cite{qin2025unicot}, whose planning writes a thinking block before the image and whose reflection critiques the current image and edits it, for up to three rounds.
This format generates a panorama and then edits it in each of three rounds, four generations per location against two for our reflection, so we run it only on the 300-location subset of \cref{sec:supp_more}, the locations of \cref{tab:gen_abl} and \cref{sec:exp_cot} of the main paper.
\Cref{tab:supp_cot_format} scores our format on the same 300 locations, so that both formats are compared location by location, and its values differ slightly from those of \cref{tab:supp_cot} on all 3{,}000 locations.
In the Uni-CoT format, planning performs like our planning, because \ours writes a description of the scene in its thinking block.
Reflection in that format edits the panorama away from the real one.
Trained without this format, \ours never judges a panorama correct and edits it in all three rounds.
Its editing instruction is again a description of the scene and not a correction.
Each edit still changes the whole panorama, the given quarter included.
The three rounds lower DINOv2 similarity to 0.747, 0.722 and 0.682, and the PSNR of the given quarter falls from 28.0 to 18.9.
One description step thus carries the gain of the chain, and correcting a draft is a skill that our training data do not teach.

\subsection{Fine-tuning on reasoned descriptions}
\label{sec:supp_cotft}

The chains above need no training, and their descriptions imitate the reference descriptions, which are written from the full panorama and name details that the inputs do not show.
Here we train \ours to write descriptions that state only what its inputs support.

\paragraph{Data.}
For 1{,}000 training locations we collect one description for each of three observations: $S$ with $P_N$, $S$ alone and $P_N$ alone.
A description faces north, covers all four directions, and keeps only statements that can be seen in or reliably inferred from its observation and that hold in the real panorama.
Gemini~4 Argon writes the descriptions from the observation, the real panorama and the reference description, where the last two serve only to verify each statement.
We drop the observation $S$ alone for locations in tunnels or indoors, which leaves 2{,}987 descriptions.
Each description gives an understanding sample, from the observation to the description, and a generation sample, from the observation and the description to the real panorama.

\paragraph{Training.}
We continue the training of \ours for 3k steps with the settings of Stage~2 and add the new samples to its data, where they make up about a quarter of the samples of each kind.
As a control, we continue for the same 3k steps on the unchanged data.

\begin{table}[t]
  \caption{Fine-tuning on reasoned descriptions: UrBench accuracy in percent on the questions of \cref{tab:urbench} of the main paper and CIDEr of captioning on the CVG-Text test set. Both lower rows continue the training of \ours for 3k steps, the last one with the reasoned descriptions added to its data.}
  \label{tab:supp_cotft_und}
  \centering
  \footnotesize
  \setlength{\tabcolsep}{2.2pt}
  \begin{tabular}{@{}lcccccccc@{}}
    \toprule
    Model & Loc. & Ret. & Ori. & Match & P & S+P & All & CIDEr \\
    \midrule
    \textbf{Ours} & 51.9 & \textbf{85.8} & 90.6 & \textbf{59.0} & \textbf{72.3} & 69.6 & 64.4 & \textbf{0.415} \\
    + 3k steps & 56.7 & 84.5 & 89.8 & 58.7 & 68.6 & 66.3 & 64.3 & 0.408 \\
    + reasoned & \textbf{60.4} & 85.0 & \textbf{93.6} & 52.6 & 69.4 & \textbf{70.0} & \textbf{66.9} & 0.408 \\
    \bottomrule
  \end{tabular}
\end{table}

\begin{table}[t]
  \caption{Fine-tuning on reasoned descriptions: DINOv2 similarity of the generated region on all 3{,}000 test locations, by the images that the model receives. In the planning columns, the model first writes a description from these images and then generates from it. In the other columns, it generates from the reference description. Both models write with the prompts of the reasoned descriptions in \cref{sec:supp_prompts}.}
  \label{tab:supp_cotft_gen}
  \centering
  \footnotesize
  \setlength{\tabcolsep}{4pt}
  \begin{tabular}{@{}lcccc@{}}
    \toprule
     & \multicolumn{2}{c}{Planning} & \multicolumn{2}{c}{Reference description} \\
    \cmidrule(lr){2-3}\cmidrule(l){4-5}
    Images & \ours & Fine-tuned & \ours & Fine-tuned \\
    \midrule
    $S$ and $P_N$ & 0.757 & \textbf{0.761} & \textbf{0.776} & 0.768 \\
    $P_N$ alone & 0.725 & \textbf{0.728} & \textbf{0.758} & 0.745 \\
    $S$ alone & 0.607 & \textbf{0.669} & 0.663 & \textbf{0.685} \\
    \bottomrule
  \end{tabular}
\end{table}

\begin{figure*}[t]
  \centering
  \includegraphics[width=\textwidth]{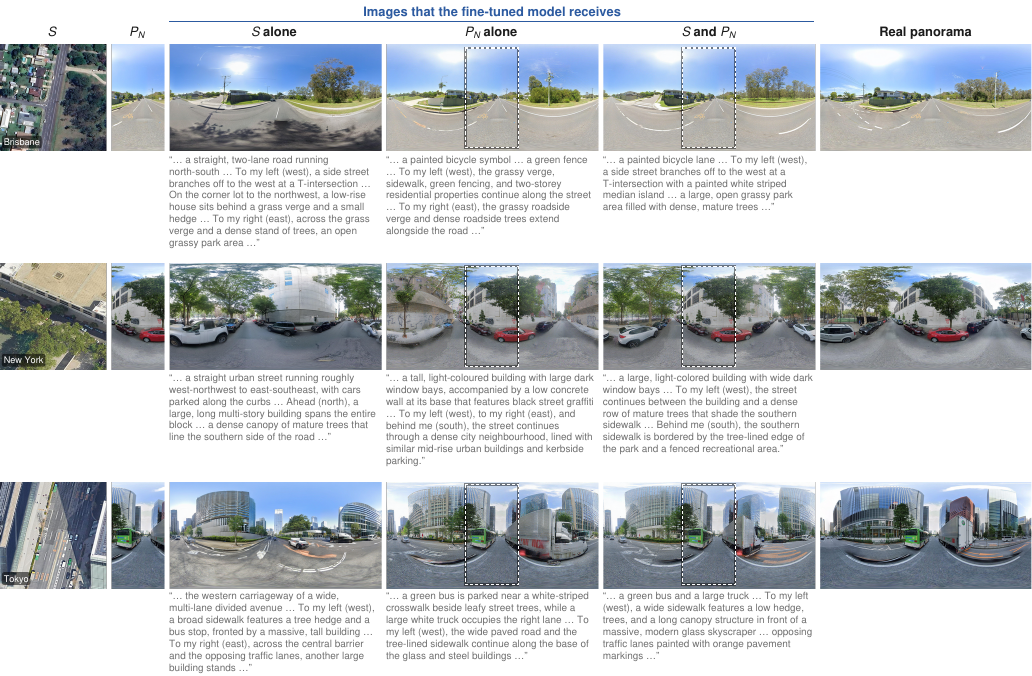}
  \caption{Descriptions and panoramas of the fine-tuned model by the images that it receives, at three test locations chosen for a visible effect of the images. In each of the three middle columns, the model writes a description from the named images and then generates the panorama from them and from this description, as in the planning columns of \cref{tab:supp_cotft_gen}. The text gives excerpts of the description. The dashed box marks $P_N$ where the model receives it.}
  \label{fig:supp_obs}
\end{figure*}

\begin{figure*}[t]
  \centering
  \includegraphics[width=\textwidth]{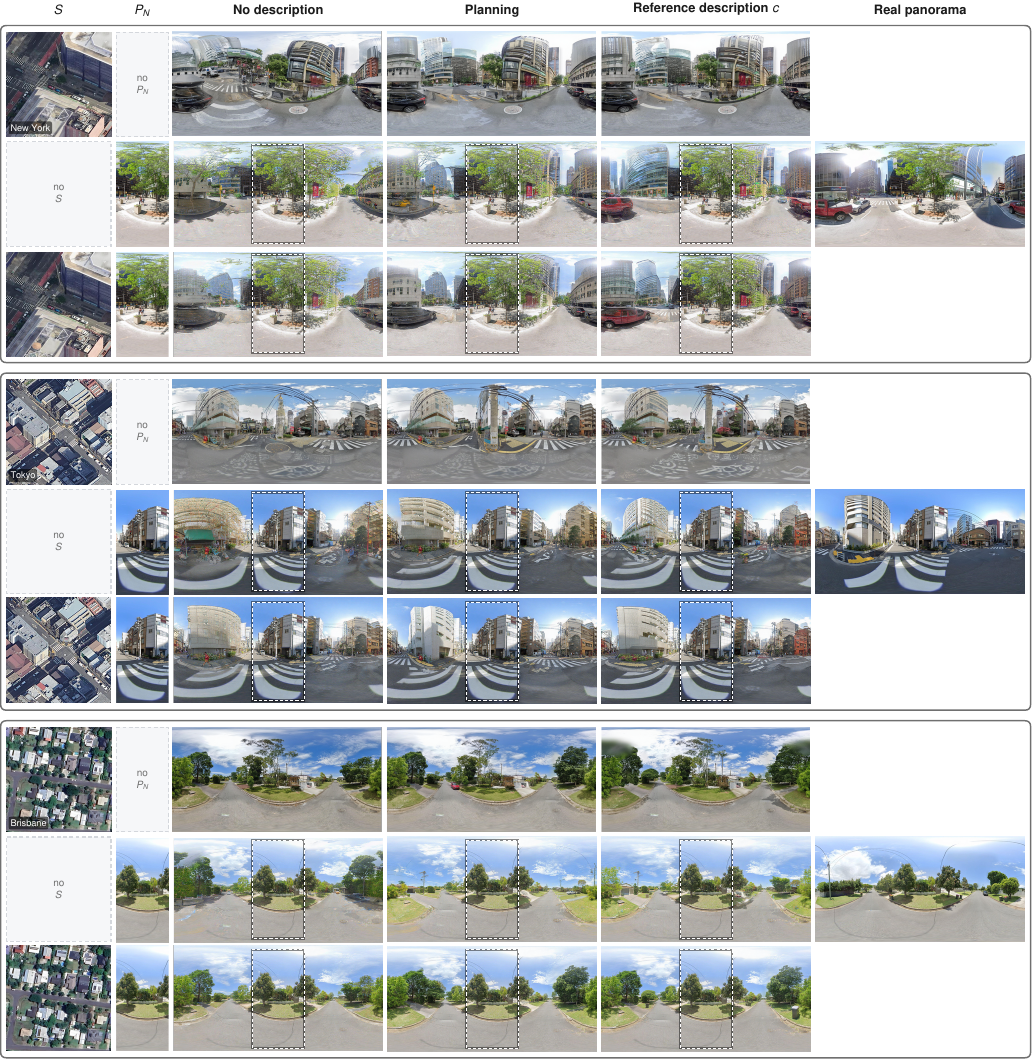}
  \caption{Generation with the fine-tuned model by the images that it receives and by the description, at three test locations chosen for a visible effect of the description. Each row gives one set of images, and a placeholder stands for the image that the model does not receive. The columns give generation without a description, planning, where the model first writes a description from these images, and generation from the reference description. The dashed box marks $P_N$ where the model receives it.}
  \label{fig:supp_obs_desc}
\end{figure*}

\paragraph{Understanding.}
\Cref{tab:supp_cotft_und} shows that the reasoned descriptions raise the UrBench accuracy over all questions to 66.9\%, above both \ours and the control.
A paired bootstrap over the questions confirms the gain against the control, so it comes from the new data and not from the additional steps.
The gains are on camera localization and orientation, while object matching falls by about six points.
The caption score stays at the level of the control.

\paragraph{Generation.}
\Cref{tab:supp_cotft_gen} compares the two models in planning, where each model generates from a description that it writes itself, and in generation from the reference description.
With $S$ and $P_N$, fine-tuning changes generation little: the fine-tuned model is slightly higher in planning and slightly lower with the reference description, and a paired bootstrap over the locations confirms both differences.
With $P_N$ alone the pattern is the same, and the difference in planning is not separated from zero.
With $S$ alone, the fine-tuned model gains clearly in both settings.
Part of this gain comes from the new generation samples without $P_N$, since the similarity with the reference description rises as well.
The rest comes from the descriptions: the gap between planning and the reference description is far smaller for the fine-tuned model.

\paragraph{Images that the model receives.}
\Cref{fig:supp_obs} shows the planning of the fine-tuned model with each set of images, together with excerpts of the descriptions that it writes.
From $S$ alone, the description gives the course of the road, the intersections and what lies on each side, and the panorama follows this layout with a sky and facades that the model invents.
From $P_N$ alone, the description details the view to the north and continues this view to the other directions, and so does the panorama.
From both images, the description joins the details of $P_N$ with the layout of $S$.
At the first location, the side street to the west appears in the panoramas from $S$ alone and from both images and is missing in the one from $P_N$ alone.
At the second location, a park lies to the south: from $P_N$ alone the model continues the wall of the given quarter on both sides of the street, and with $S$ it draws the trees of the park there.

\paragraph{Description.}
\Cref{fig:supp_obs_desc} crosses the three sets of images with three descriptions: none, the one that the model writes in planning, and the reference description.
Without a description, the directions that the images leave open hold warped roads and buildings, most clearly with $P_N$ alone.
With planning, these directions show an ordinary street of the city, and the reference description adds objects that neither image shows, such as the red truck at the first location.
One image with an empty description is an input that the model never saw in training, so a part of the difference with one image comes from the unseen input.
We ran generation from one image without a description on 237 locations of the 300-location subset.
On these locations, planning is higher than no description in DINOv2 similarity for every set of images, and a paired bootstrap over the locations confirms it.

\section{Details of the ablation studies}
\label{sec:supp_abl}

This section gives the training of every row of \cref{tab:abl} of the main paper and the measurements behind \cref{sec:exp_abl}.

\begin{table}[t]
  \caption{Training of the rows of \cref{tab:abl} of the main paper. Und.\ and Gen.\ count the understanding and generation samples that a run sees.}
  \label{tab:supp_runs}
  \centering
  \footnotesize
  \setlength{\tabcolsep}{3pt}
  \begin{tabular}{@{}lccc@{}}
    \toprule
    Model & GPUs $\times$ steps & Und. & Gen. \\
    \midrule
    \multicolumn{4}{@{}l}{\emph{From the base model}} \\
    Captioning only & $6\times13$k & 78k & 0 \\
    Generation only & $6\times13.3$k & 0 & 80k \\
    Generation without $P_N$ & $6\times4.6$k & 0 & 28k \\
    Captioning, then generation & $6\times15$k & 60k & 30k \\
    Stage~1 & $8\times10$k & 80k & 80k \\
    Stage~1 + condition dropout & $6\times13.3$k & 80k & 80k \\
    \midrule
    \multicolumn{4}{@{}l}{\emph{From Stage~1}} \\
    Without generation & $6\times7$k & 42k & 0 \\
    Other-building distractors & $8\times5$k & 40k & 40k \\
    \textbf{Ours} & $6\times7$k & 42k & 42k \\
    \bottomrule
  \end{tabular}
\end{table}

\paragraph{Runs.}
\Cref{tab:supp_runs} lists the training of each row.
In every step, a joint run processes one understanding and one generation sample per GPU and a single-task run one sample of its task, so a run sees as many samples of a kind as its GPUs times its steps.
All runs use the learning rate of \cref{tab:supp_hparams}.
Generation only was trained in two parts of 4.6k and 8.7k steps with a new optimizer for the second part.
Captioning, then generation starts from the captioning-only model at 10k steps and trains generation alone for 5k steps.
Without generation sees the understanding samples of \ours in the same order.
The comparisons below are paired, and their bootstrap resamples the questions or the locations.

\paragraph{Generation helps understanding.}
Without generation and \ours differ only in the generation samples.
Without them, the accuracy falls over all questions, on orientation, where the drop is largest, and on the attribute recognition questions, and a paired bootstrap confirms these three differences.
It does not separate the differences on the other three tasks from zero: object matching and image retrieval are lower without generation, and camera localization is higher.
Captioning is the same in both runs in BLEU-4, ROUGE-L and BERTScore.

\begin{table}[t]
  \caption{Cross-view generation on all 3{,}000 test locations for the rows of \cref{tab:abl} of the main paper that are trained on generation.}
  \label{tab:supp_abl3000}
  \centering
  \footnotesize
  \setlength{\tabcolsep}{2.5pt}
  \begin{tabular}{@{}lccccc@{}}
    \toprule
    Model & PSNR$\uparrow$ & SSIM$\uparrow$ & LPIPS$\downarrow$ & DINOv2$\uparrow$ & FID$\downarrow$ \\
    \midrule
    Generation only & \textbf{14.72} & \textbf{0.402} & 0.500 & 0.726 & 28.9 \\
    Generation without $P_N$ & 11.64 & 0.312 & 0.585 & 0.731 & \textbf{16.2} \\
    Captioning, then generation & 14.07 & 0.326 & 0.602 & 0.568 & 71.2 \\
    Stage~1 & 13.89 & 0.352 & 0.500 & 0.741 & 30.2 \\
    Stage~1 + condition dropout & 14.58 & \textbf{0.402} & 0.479 & 0.737 & 27.5 \\
    Other-building distractors & 14.15 & 0.385 & 0.485 & 0.750 & 23.0 \\
    \textbf{Ours} & 14.32 & 0.392 & \textbf{0.464} & \textbf{0.776} & 19.5 \\
    \bottomrule
  \end{tabular}
\end{table}

\paragraph{Captioning helps generation.}
Generation only and Stage~1 see 80k generation samples each.
\Cref{tab:supp_abl3000} gives every row with generation on all 3{,}000 test locations.
The two runs reach the same LPIPS, and Generation only is lower in DINOv2 similarity, which a paired bootstrap over the locations confirms.
Generation only has the higher PSNR and SSIM.
From Stage~1 to \ours, all four region metrics and FID improve.

\paragraph{Captioning alone and in sequence.}
Captioning only sees 78k captions against the 80k of Stage~1.
The two runs agree closely in BLEU-4, ROUGE-L and BERTScore, and Captioning only is higher in CIDEr.
In the sequential run, the 5k steps of generation halve the CIDEr of its captioning-only start.
Its generation is compared on the 300-location subset with the first part of Generation only, which has seen 28k samples against its 30k.
The sequential run is worse in both LPIPS and DINOv2 similarity, and a paired bootstrap confirms both differences.

\paragraph{Generation without $P_N$.}
This run is trained and tested on $S$ and $c$ alone, with the prompt without $P_N$ of \cref{sec:supp_prompts}.
It generates the whole panorama, and its scores cover the same three quarters as those of the other rows.
In \cref{tab:supp_abl3000} it has the lowest FID of all rows together with the second highest LPIPS, which shows again that FID does not test whether a panorama matches its location.

\begin{table}[t]
  \caption{Stage~1 with and without condition dropout when one input is removed at test time, on all 3{,}000 test locations.}
  \label{tab:supp_drop}
  \centering
  \footnotesize
  \setlength{\tabcolsep}{3.5pt}
  \begin{tabular}{@{}lcccc@{}}
    \toprule
     & \multicolumn{2}{c}{Stage~1} & \multicolumn{2}{c}{+ condition dropout} \\
    \cmidrule(lr){2-3}\cmidrule(l){4-5}
    Input at test time & LPIPS$\downarrow$ & DINOv2$\uparrow$ & LPIPS$\downarrow$ & DINOv2$\uparrow$ \\
    \midrule
    Full input & 0.500 & 0.741 & 0.479 & 0.737 \\
    Without $S$ & 0.507 & 0.716 & 0.499 & 0.711 \\
    Without $P_N$ & 0.659 & 0.580 & 0.602 & 0.678 \\
    Without $c$ & 0.509 & 0.676 & 0.502 & 0.686 \\
    \bottomrule
  \end{tabular}
\end{table}

\paragraph{Condition dropout.}
The row Stage~1 + condition dropout repeats Stage~1 with one change to the generation samples.
Half of them keep all three inputs, and each of the others loses one of $S$, $P_N$ and $c$, chosen at random.
A sample without $S$ drops the sentence on the satellite image from its instruction, a sample without $P_N$ uses the prompt without $P_N$ of \cref{sec:supp_prompts}, and a sample without $c$ leaves the description empty.
\Cref{tab:supp_drop} compares the two models when one input is removed at test time.
With all inputs, condition dropout lowers LPIPS and leaves DINOv2 similarity almost unchanged.
Its largest effect is on generation without $P_N$, an input that Stage~1 never sees in training, where both metrics improve by a wide margin.
Without $c$, DINOv2 similarity falls for both models, and only slightly less with condition dropout.
A model trained with empty descriptions thus loses almost as much, so most of this loss reflects the content that the description supplies and not an input unseen in training.

\section{Prompts}
\label{sec:supp_prompts}

Text in braces is replaced for each sample.

\paragraph{Cross-view generation.}
\begin{prompt}
[Task]\\
Complete the full 360-degree equirectangular street-view panorama. The given street-view image is the north-facing center quarter crop of the panorama; keep this known north-facing quarter unchanged and outpaint the remaining three quarters (east, south, and west). A top-down satellite image of the same location is also provided as a reference.\\[3pt]
[Description]\\
\{description\}
\end{prompt}

\paragraph{Cross-view generation without $P_N$.}
\begin{prompt}
[Task]\\
Generate the full 360-degree equirectangular street-view panorama at the location shown in the provided top-down satellite image. The center of the panorama should face north. Make the panorama consistent with the satellite image and the description.\\[3pt]
[Description]\\
\{description\}
\end{prompt}

\paragraph{Captioning.}
\begin{prompt}
You are now standing at the location shown in this panorama. Describe the surrounding environment in one coherent paragraph. Focus on roads, buildings, shops/signs, vehicles, greenery, and notable landmarks. Use first-person perspective (\textquotedbl I am ...\textquotedbl).\\[3pt]
Style example (ground-truth style to imitate):\\
I am on a wide urban street running north-south, with multi-story buildings on both sides. To my left, there are storefronts with clear signage and parked cars along the curb. To my right, I can see a mix of commercial facades, a bus stop, and street trees that add greenery to the scene. The sidewalks are well maintained, and traffic markings are clearly visible, giving the area a busy but orderly city atmosphere.
\end{prompt}

\paragraph{Planning.}
The cross-view captioning step of the planning chain in \cref{sec:exp_cot} of the main paper replaces the first sentence of the captioning prompt with the text below and keeps the rest.
\begin{prompt}
The first image is a top-down satellite image of a location (north is up). The second image is the north-facing quarter of the 360-degree street-view panorama taken at the center of the satellite image. Imagine you are standing at this location, facing north. Use the street-view image for what is in front of you (north), and infer what is to your left (west), to your right (east), and behind you (south) from the satellite image.
\end{prompt}

\paragraph{Reflection.}
The second description step of the reflection chain replaces the first sentence of the captioning prompt with the text below and keeps the rest.
\begin{prompt}
The first image is a top-down satellite image of a location (north is up). The second image is the real north-facing quarter of the 360-degree street-view panorama taken at the center of the satellite image. The third image is a draft panorama generated for this location; its west, south and east parts were imagined and may be wrong. Imagine you are standing at this location, facing north. Check the draft against the satellite image and the real north-facing view, and correct anything that does not match.
\end{prompt}

\paragraph{Reasoned descriptions.}
The fine-tuning of \cref{sec:supp_cotft} uses the prompt below for the observation $S$ with $P_N$.
The prompts for $S$ alone and for $P_N$ alone describe their single image and keep the last two sentences.
\begin{prompt}
The first image is a top-down satellite image of a location (north is up); the street-view camera is at its centre. The second image is the north-facing quarter of the 360-degree street-view panorama taken there. Imagine you are standing at this location, facing north. Describe the full 360-degree surroundings in one first-person paragraph (\textquotedbl I am ...\textquotedbl): use the street view for what is ahead, and reason from the satellite image and the street view about what is to your left, to your right and behind you. Write directions as ahead (north), to my left (west), to my right (east), behind me (south). State only what can be seen or reliably inferred (road layout, building scale and use, greenery, water, district character); do not invent shop names, signs or other details that cannot be known.
\end{prompt}

\paragraph{Uni-CoT format.}
Both chains in the Uni-CoT format start with the system prompt of Uni-CoT below, followed by $S$, $P_N$ and the task text of the cross-view generation prompt.
\begin{prompt}
You are an intelligent assistant designed to answer questions accurately and improve through self-evaluation; for each question, follow this three-step process: (1) Initial Answer Generation: generate a complete, thoughtful answer using your current knowledge, and if generating an image, first think through the planning process enclosed in <think>...</think> tags before outputting the image; (2) Self-Reflection: critically evaluate your response for factual correctness, logical soundness, and alignment with the question's intent, and enclose this reflection in <sr>...</sr> tags; (3) Correction and Regeneration: if issues are found, write a brief modification suggestion enclosed in <sugg>...</sugg> and regenerate an improved answer accordingly.
\end{prompt}
\ours then writes its thinking block, and the first panorama is generated with the cross-view generation prompt, whose description is the text of the thinking block.
In each reflection round, \ours sees the current panorama and writes an evaluation and a suggestion.
Unless the suggestion states that no editing is needed, the request below turns it into an editing instruction, with which \ours edits the current panorama.
\begin{prompt}
Rewrite the text within the <sugg>...</sugg> tags to make it more specific and detailed as an editing instruction. Ensure that only the revised instruction is enclosed within <sugg>...</sugg> tags.
\end{prompt}

\paragraph{Orientation.}
The first two lines precede the satellite image and the panorama.
\begin{prompt}
This is a satellite image:\\
This is a panoramic street view image:\\
The four directions: North (N), South (S), East (E), and West (W) are already marked on the satellite view image.\\
The panoramic street view image is taken from the center of the area shown in the satellite image.\\
The panoramic street view image is split into four sections vertically, numbered from 1 to 4 as shown in the image.\\
The task is to answer which section of the panoramic street view image corresponds to the true north direction.
\end{prompt}

\paragraph{Camera localization.}
\begin{prompt}
Here is a satellite view image:\\
Here is a street view image of the same location:\\
The satellite image is divided into four quadrants (1, 2, 3, 4). The exact shooting point of the street view image corresponds to a specific location on the satellite view image. You need to compare the key landmarks or distinctive features in both images to determine which quadrant (1, 2, 3, 4) of the satellite image shows the shooting location of the street view image.
\end{prompt}

\paragraph{Image retrieval.}
The question from a satellite image to panoramas is shown, and the other direction exchanges the two views.
\begin{prompt}
You are provided with one satellite view image:\\
Which of the following four images correctly represents the street view of the image?
\end{prompt}

\paragraph{Object matching.}
The question from the satellite image to the panorama is shown, and the other direction exchanges the two views.
The first two lines precede the satellite image and the panorama, and \{k\} is the index of the marked box.
\begin{prompt}
This is a satellite image:\\
This is a panoramic street view image:\\
What are the coordinates of the building in bounding box \{k\} of the satellite image on the panoramic street view image?
\end{prompt}

\paragraph{Object attribute recognition.}
The first block is the question on the panorama alone, whose first line precedes the panorama.
The second block is the question on both views, whose first two lines precede the satellite image and the panorama.
\begin{prompt}
This is a street view image:\\
What is the land use type of the building framed in red in the given image?
\end{prompt}
\begin{prompt}
This is satellite image:\\
This is a street view image:\\
These two images depict the same scenario from different point of view, one building is framed in red in both images. What is the land use type of the framed building?
\end{prompt}
Both questions offer the five options below in random order.
\begin{prompt}
residential\\
mixture of residential and commercial\\
mixture of commercial and office\\
industrial, manufacturing, public facilities, or institutions\\
others
\end{prompt}

\paragraph{Answer format.}
Orientation, camera localization, object matching and object attribute recognition questions end with the first block below, and image retrieval questions with the second.
\begin{prompt}
[Task] \{task\}\\[3pt]
\{options\}\\[3pt]
[Output Format]\\
Output the option letter followed by the option content, e.g. \textquotedbl A. 1\textquotedbl.\\
Do not output any other text.\\
Answer:
\end{prompt}
\begin{prompt}
[Task] image-retrieval\\[3pt]
[Output Format]\\
Output exactly ONE uppercase letter: A, B, C, or D.\\
Do not output any other text.\\
Answer:
\end{prompt}

\end{document}